\documentclass{article}

\usepackage[main, final]{neurips_2026}

\usepackage[utf8]{inputenc} %
\usepackage[T1]{fontenc}
\usepackage[scaled,var0]{inconsolata}
\usepackage{url}            %
\usepackage{booktabs}       %
\usepackage{amsfonts}       %
\usepackage{amsmath}        %
\usepackage{nicefrac}       %
\usepackage{microtype}      %
\usepackage{xcolor}         %
\usepackage{graphicx}       %
\graphicspath{{figures/}}   %
\usepackage{float}          %
\usepackage{epigraph}
\usepackage{etoolbox}
\usepackage[most]{tcolorbox}
\usepackage{enumitem}
\usepackage[color=red!20,textsize=tiny]{todonotes}
\usepackage{multirow}

\definecolor{primary}{RGB}{133, 77, 14}
\usepackage[colorlinks=true,allcolors=primary]{hyperref}
\setcitestyle{round}

\newcommand{\algname}{UC}

\title{Cross-Model Circuit Discovery}

\author{%
  Harrish Thasarathan$^{1,2}$\thanks{Corresponding author: \texttt{harryt@yorku.ca}} \hspace{0.6em}
  Matthew Kowal$^{3}$ \hspace{0.6em}
  Thomas Fel$^{3}$ \hspace{0.6em}
  Konstantinos G. Derpanis$^{1,2}$ \\[0.4em]
  $^{1}$York University \qquad $^{2}$Vector Institute \qquad $^{3}$Goodfire AI
}

\begin{document}

\maketitle

\begin{abstract}
Consider two large vision models. They process the same image and both correctly predict the class ``rabbit.'' How much of the circuit computation along the way was shared? 
Model diffing offers a natural lens on this question. So far, however, it has largely operated on a single layer and at the level of representations rather than circuits. 
In this work, we introduce Universal Circuits (\algname{}s), enabling model diffing at the circuit level. Specifically, we extend cross-layer transcoders (CLTs) across both layers and models, with losses that encourage sparsity for interpretability and output fidelity for faithfulness.
We train \algname{}s between pairs of large pretrained vision models.  We find that a compact cross-model intersection of pruned class circuits, typically a few hundred universal (shared) features per class, recovers most of the full-circuit classification accuracy in most cases, while a complementary set of universal features (hundreds per class) is kept by only one model's circuit, reflecting how each model weights shared concepts differently in its own representations.
To demonstrate a downstream use of \algname{}, we transfer linear probes for held-out classes from one model to another through the shared concept space, with no gradient steps in the new model.
More broadly, our work demonstrates that large vision models leverage shared multi-layer algorithms for downstream performance, and that these algorithms can be discovered, compared, and reused across models. Code: \href{https://github.com/YorkUCVIL/UniversalCircuits}{github.com/YorkUCVIL/UniversalCircuits}.
\end{abstract}

\begin{figure}[h]
    \centering
    \includegraphics[width=\linewidth]%
    {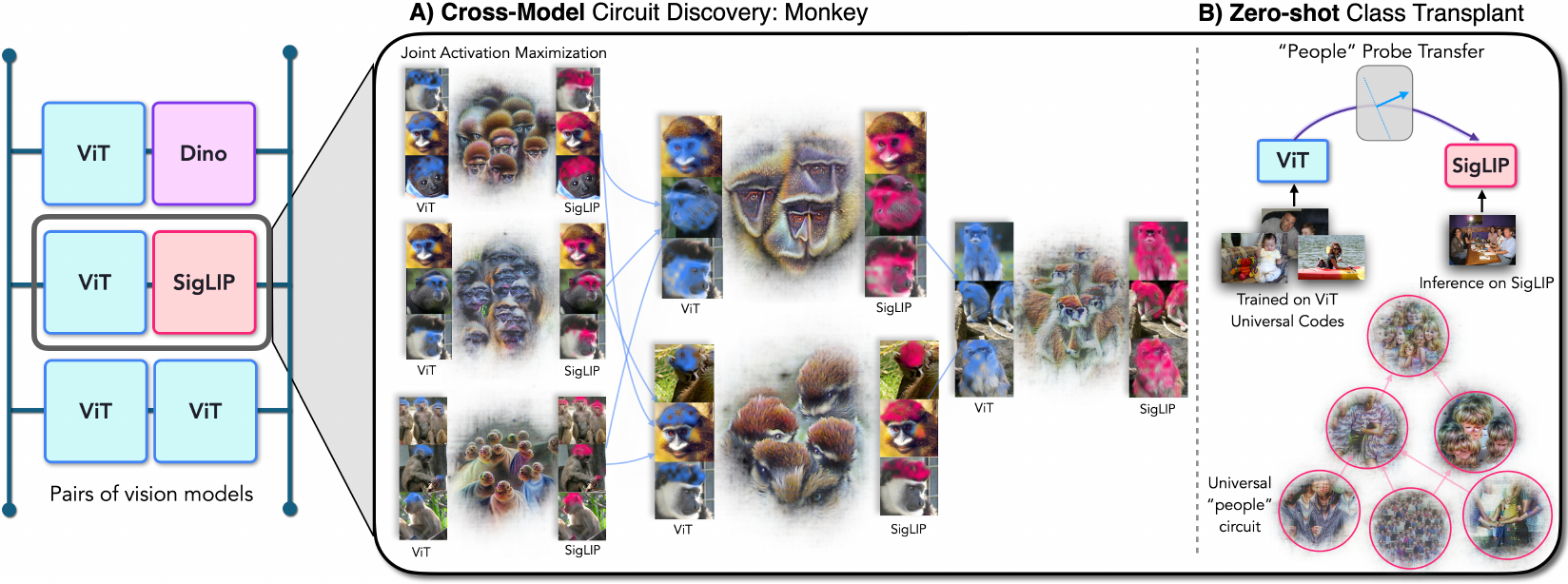}%
     \caption{\textbf{Overview of cross-model circuit discovery.} (A) We introduce a learning-based framework for discovering concept-based circuits that exist in common between separately trained deep neural networks. We achieve this by learning to align a per-layer concept basis, allowing us to construct comparable circuits from a shared pool of interpretable concepts across layers. (B) We demonstrate that cross-model circuits are functionally important through zero-shot transplant of a concept-space probe trained on one model to the other and visualize the corresponding cross-model circuit.}
    \label{fig:intro_teaser}
\end{figure}

\section{Introduction}\vspace{-0.3cm}
A growing body of evidence suggests that deep neural networks, despite differences in training data and objectives, independently develop (partially) shared representations of the world \citep{moschella2022relative, huh2024platonic, sucholutsky2023getting,muttenthaler2022human, hermann2020shapes,chen2023going}.
Recent work on cross-model concept discovery has given this hypothesis an interpretable footing: by jointly training sparse dictionaries across models, one can recover shared \emph{features} that fire on the same inputs across architectures and objectives \citep{thasarathan2025universal,bhalla2024interpreting,
kowal2024understanding,parekh2024concept,dhimoila2026cross,papadimitriou2025interpreting,pach2025sparse}.
As these features are aligned across models, they also make model \textit{diffing} \citep{lindsey2024sparse, jiralerspong2026cross} possible: by measuring which features are shared and which are model-specific, we can study how training data, objectives, and architectures can impact important model properties (e.g., generalization), or audit safety-relevant behaviours (e.g., diagnosing failure modes)~\citep{geirhos2020shortcut, d2020underspecification, raji2019actionable,
buolamwini2018gender, anwar2024foundational}.
Yet a feature, however semantically aligned, is not how models make decisions. Instead, they compose concepts across layers into a \emph{circuit}: a structured sequence of computations that turns inputs into decisions
\citep{olah2020zoom, cammarata2020thread, olah2020an,
bricken2023monosemanticity, templeton2024scaling,
ameisen2025circuit, marks2025sparse, conmy2023automated,
wang2023interpretability, meng2022locating, kowal2024visual}.

Robust methods for discovering shared and unique circuits across different models remain unexplored. Existing cross-model alignment methods 
\citep{thasarathan2025universal, nasiri2025sparc, jiralerspong2026cross,lindsey2024sparse,
bhalla2024interpreting, kowal2024understanding, parekh2024concept,papadimitriou2025interpreting,dhimoila2026cross}
operate at the level of individual layers, but a layer provides only a
snapshot of computation. Consequently, sharing a feature at one layer says little about whether two models
actually share the algorithm that produced it or the computation it supports downstream~\citep{makelov2023subspace, paulo2025sparse, fel2025archetypal,
gresele2020incomplete}. Conversely, various interpretability tools have emerged for tracing multi-layer circuits in both vision~\citep{kowal2024visual, rajaram2024automatic, joseph2023vit, joseph2025prismaopensourcetoolkit,fel2023craft,lepori2023neurosurgeon} and language models~\citep{ameisen2025circuit, marks2025sparse,meng2022locating,wang2023interpretability,huben2024sparse, conmy2023automated}, but they consider single models and offer no mechanism for comparing circuits across networks.
A method for cross-model circuit analysis that combines both multi-layer circuit-tracing properties with the cross-model alignment properties of universal concept dictionaries, would enable a more holistic view of how models share computation.

To this end, we introduce Universal Circuits (\algname{}s), a generalization of Cross-Layer Transcoders (CLTs)~\citep{ameisen2025circuit} trained jointly across multiple models to expose both shared and model-specific circuits across the last six MLP blocks, with attention outside the extracted graph. Whereas CLTs model circuits within a single network, \algname{}s do so both within and across networks simultaneously, combining hard concept alignment, model-specific capacity, hybrid cross-prediction, and classifier-in-the-loop training so that the shared feature space is aligned for both activation reconstruction and downstream classification. To probe how this functional alignment behaves under increasing representational divergence, we organize evaluation around three ViT-family pairs differing in training recipe and data (ViT~\citep{dosovitskiy2020image}, DinoV1~\citep{caron2021emerging}, and SigLIP~\citep{zhai2023sigmoid}). We find that vision transformers converge on a small set of shared subcircuits accounting for a disproportionately large fraction of each model's classification capability, mirroring the single-layer findings of \citet{thasarathan2025universal}. The \emph{intersection}, the universal features both models independently keep, constitutes only 21--42\% of the union of the two pruned circuits, yet typically recovers around 90\% of full-circuit classification. Universal features outside this intersection play a smaller functional role, with model-specific features becoming more important as divergence grows, giving a graded rather than binary picture of circuit-level convergence. 
Finally, we demonstrate \algname{}s as a tool for probe transplantation. A concept-space probe trained on one model for a held-out class transfers zero-shot to the other, and the concept bridge, a closed-form ridge readout fit on unlabeled target images, carries it into the target model's residual stream for circuit extraction, where naive decoder composition fails ($\sim$0.97 vs.\ $\sim$0.5 AUROC).

To recap, our main contributions are as follows. We introduce \algname{}, the first method for discovering shared circuits across both models and layers, and apply it to large vision models. To make this possible, we adapt cross-layer transcoders \citep{ameisen2025circuit} from language to vision with a softmax-KL objective on class logits and class-level circuits for classification, and introduce a \emph{hybrid cross-reconstruction} objective that aligns what universal features represent across models, building on hard index binding \citep{nasiri2025sparc} and the shared and model-specific partition of \citet{jiralerspong2026cross}. Applying \algname{} to three ViT-family pairs whose training objectives and data increasingly diverge (ViT--ViT, DinoV1--ViT, SigLIP--ViT), we show several findings: (i) aligned models converge on small shared subcircuits that account for a disproportionate share of classification ability, (ii) universal features kept by only one model's circuit are less functionally relevant, while model-specific features become more relevant as models diverge, and (iii) the earliest layers hold the largest share of shared circuitry, and per-layer agreement declines with depth for the more divergent pairs while staying roughly constant for ViT--ViT. We further show that this shared feature space supports zero-shot probe transplantation for held-out classes via a closed-form residual-stream readout, enabling class-level per-model circuit comparison for novel classes and demonstrating a practical use of the framework.

\section{Related Work}

\noindent\textbf{Vision interpretability.}\hspace{1em}
Early vision interpretability used gradients or masking-based approaches to determine the importance of individual pixels to outputs 
\citep{simonyan2013deep, selvaraju2017gradcam, bach2015pixel, petsiuk2018rise, fong2017meaningful,fel2021sobol}.
These methods show \textit{where} the model is looking but not \textit{what} it is looking at
\citep{hase2020evaluating,hsieh2020evaluations,nguyen2021effectiveness,colin2022cannot,kim2021hive,sixt2020explanations,adebayo2018sanity}.
Concept-based interpretability addresses this issue by probing or clustering a model's activations into a set of supervised or unsupervised localized features \citep{kim2018interpretability, bau2017network,ghorbani2019towards,fel2023holistic,oikarinen2022clip,rao2024discover}. This approach has seen success in extracting human-interpretable concepts from both images \citep{zhang2021invertible, fel2023craft,fel2023holistic,graziani2023concept,vielhaben2023multi} and videos \citep{kowal2024understanding}. 
Sparse Autoencoders (SAEs)~\citep{huben2024sparse, bricken2023monosemanticity, rajamanoharan2024jumping, gao2024scaling, surkov2024unpacking, gorton2024missing, bhalla2024interpreting}, a dictionary learning method~\citep{tovsic2011dictionary,rubinstein2010dictionaries,elad2010sparse,mairal2014sparse,dumitrescu2018dictionary} building on early work in sparse coding~\citep{olshausen1996emergence, olshausen1997sparse, lee2006efficient,foldiak2008sparse,rentzeperis2023beyond}, have emerged as the tool of choice for unsupervised concept learning. First popularized in language interpretability, they have since been applied to a range of frontier vision models~\citep{joseph2025prismaopensourcetoolkit, fel2025archetypal,rao2024discover}.
Despite SAEs producing causally relevant features, single-layer decompositions are not unique: many sparse codes can fit the same activations, and there is no guarantee that any one of them recovers the underlying generating factors. Recent geometric analyses of SAE features~\citep{fel2025into} further suggest that single-layer structure alone may be insufficient, as features at a given layer appear to be composed from those at earlier layers.

\noindent\textbf{Circuit-based interpretability.}\hspace{1em}
\textit{Circuits} discover concepts as nodes at multiple layers in a model and compute attributions between nodes. One line of work aims to discover circuits in models where neurons represent concepts \citep{cammarata2020thread, olah2020an, conmy2023automated, bau2017network, shaham2024multimodal,marks2025sparse}, while 
later work extends this to distributed representations \citep{kowal2024visual}. The leading approach, cross-layer transcoders (CLTs), trains an SAE with a dictionary shared across multiple layers~\citep{ameisen2025circuit}. 
Another recent work trains a model from scratch using sparsity regularization to produce an intrinsically interpretable and sparse model~\citep{gao2025weight}. While these approaches learn concepts composed across layers, none has been extended to the cross-model setting, which is the focus of our work.

\noindent\textbf{Feature Universality.}\hspace{1em}
A growing body of work studies what information is shared across different DNNs. Representational alignment methods measure the similarity or mutual information between representation spaces, either across different models or between biological and artificial systems~\citep{kriegeskorte2008representational,sucholutsky2023getting}. These approaches often require paired data, such as image-text pairs, to compare how different systems encode the same inputs across modalities. Recent work has argued based on these approaches that foundation models may converge toward a shared, \textit{Platonic} representation of the world despite differences in training modality~\citep{huh2024platonic}, though this claim remains debated~\citep{groger2026revisiting}. A related line of work looks for shared features across models trained on different tasks by comparing their activations post hoc, including Rosetta \textit{Neurons}~\citep{dravid2023rosetta} and Rosetta \textit{Concepts}~\citep{kowal2024understanding}. More recent methods train sparse autoencoder variants jointly across models to \textit{diff} their learned concepts, as in Universal SAEs~\citep{thasarathan2025universal} and crosscoders~\citep{lindsey2024sparse, jiralerspong2026cross}. These methods make it possible to identify shared and model-specific concepts at a single layer. In contrast, we introduce a method for discovering shared circuits across both models and layers.

\section{Method}
\label{sec:method}

In this section, we first review the cross-layer transcoder (CLT) \citep{ameisen2025circuit} (\S\ref{sec:method:clt}), originally developed for tracing computational circuits in language models (see \S\ref{sec:appendix:clt-recap} for the full self-contained recap of the CLT architecture and the per-image circuit discovery pipeline we adopt for each model individually). Its defining property, and the reason we use it over single-layer sparse autoencoders, is that a CLT learns how features write across layers, enabling the tracing of cross-layer circuits representing model computation. We then describe our proposed extension across models, Universal Circuits (\S\ref{sec:method:uclt}).

\paragraph{Notation.} 
Vectors and matrices are bold ($\boldsymbol{z}, \boldsymbol{D}$); scalars and indices are plain. Lowercase denotes individual vectors ($\boldsymbol{x}^M_{i, \ell}$); capitals denote matrices formed by stacking those vectors row-wise across a batch ($\boldsymbol{X}^M_\ell$). Indices: $i$ image, $\ell$ CLT layer, $f$ feature, $c$ class. Model identifier $M \in \{A, B\}$ is always a superscript. A class subscript $c$ is omitted in subsections that fix a single class.

\subsection{Background: Cross-Layer Transcoders (CLTs)}
\label{sec:method:clt}

The CLT \citep{ameisen2025circuit} replaces a transformer's MLPs with a sparse dictionary that traces feature composition across the depth of a single model. A per-layer encoder $\boldsymbol{E}_\ell$ maps the residual at layer $\ell$ to a sparse code $\boldsymbol{z}_\ell \in \mathbb{R}^{d_\text{feat}}$ via batch-top-$k$ \citep{bussmann2024batchtopk}. For a source layer $s$ and write layer $w$ with $w \ge s$, a decoder bank $\{\boldsymbol{D}_{s, w} \in \mathbb{R}^{d_\text{feat} \times d_\text{model}}\}_{s \le w}$ writes those features back into the residual stream: each row of $\boldsymbol{D}_{s, w}$ is one feature's write direction from $s$ into $w$.
Stacking codes across a batch as $\boldsymbol{Z}_s \in \mathbb{R}^{n \times d_\text{feat}}$, the write-layer reconstruction sums contributions across all preceding sources,
\begin{equation}
  \widehat{\boldsymbol{Y}}^M_w \;=\; \sum_{s \le w} \boldsymbol{Z}^M_s\, \boldsymbol{D}^M_{s, w}, \qquad \widehat{\boldsymbol{Y}}^M_w \in \mathbb{R}^{n \times d_\text{model}}.
\end{equation}
This per-$(s, w)$ structure induces a feature-to-feature write graph across depth, enabling circuit-tracing rather than only concept-recovering. The encoder--decoder \textit{bank} (i.e., multi-layer collection) is trained against the original MLP outputs by a self-reconstruction objective,
\begin{equation}
  \mathcal{L}_\text{self} \;=\; \sum_w \big\|\widehat{\boldsymbol{Y}}_w - \boldsymbol{Y}_w\big\|_F^2 \;+\; \lambda_\text{aux}\, \mathcal{L}_\text{aux},
  \label{eq:self}
\end{equation}
with $\mathcal{L}_\text{aux}$ the top-$k$ auxiliary loss \citep{gao2024scaling} that revives features ranking highly in pre-activation but outside the active set. An end-to-end objective \citep{braun2024identifying, ameisen2025circuit} further constrains the CLT-substituted forward pass to remain faithful to the frozen base classifier through a softmax-KL loss on class logits. Circuits are extracted per-input as pruned attribution graphs over the CLT-substituted forward pass; full architectural mechanics, attribution-graph construction, and pruning details are in \S\ref{sec:appendix:clt-recap}.

\begin{figure}[t]
    \centering
    \includegraphics[width=0.95\linewidth]
    {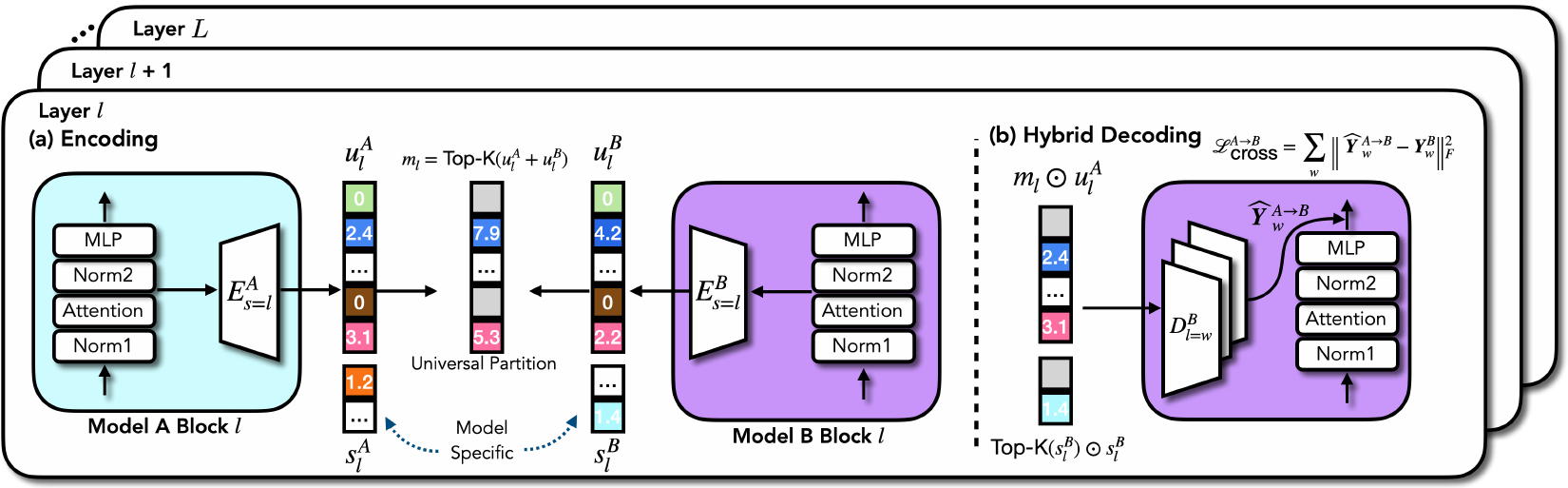}%
     \caption{\textbf{Cross-model, cross-layer alignment.} To discover cross-model circuits, we introduce an objective to first align the per-layer concept-basis between distinct models. For each model under consideration, an encoder $E^M_l$ is assigned with corresponding decoder bank $D^M_{s,w}$, representing the set of concept dictionaries from  preceding source layer $s$ which contribute to write layer $w=l$. We partition the encoded concept activation $z_{l}$ from each per-layer encoder into $u^M_l$ and $s^M_l$ and bind the universal partition across models by applying batch-$\mathrm{TopK}(\cdot)$ to $\sum_{M} u_l^M$, forming a sparse mask over our universal representation. To encourage alignment, we reconstruct $\widehat{\boldsymbol{Y}}^{A \to B}_w$, the post-MLP activations of model $B$ by decoding the post sparsified hybrid activations of $[u^A_l, s^B_l]$ through $B$'s decoder bank. }
     \vspace{-10pt}
    \label{fig:method_fig}
\end{figure}

\subsection{Universal Circuits}
\label{sec:method:uclt}

\subsubsection{Model Architecture}\label{sec:architecture}
Following Dedicated Feature Crosscoders \citep{jiralerspong2026cross}, we partition each model's features into a universal and a model-specific slice. For each frozen pretrained vision transformer $M$, we replace the native head with a randomly initialized linear classifier over mean-pooled patch tokens. Each classifier is trained from scratch with the backbone frozen, ensuring a consistent head architecture across models and making upstream training the only variable across the model pairs under analysis. The rationale for mean-pool over alternatives like SigLIP's attention head, and how this shapes CLT features is provided in \S\ref{sec:appendix:training}.

A Universal Circuit operates jointly over a pair of models (Fig.~\ref{fig:method_fig}a), by instantiating one CLT bank per model. For a model pair $(A, B)$, the bank associated with model $M_ {\in \{A, B\}}$ consists of a per-(model, layer) encoder $\boldsymbol{E}^M_\ell$ and a per-$(s, w)$ decoder bank $\{\boldsymbol{D}^M_{s, w}\}$, each trained against the corresponding model's MLP outputs via $\mathcal{L}^M_\text{self}$ (Eq.~\ref{eq:self}). What makes the architecture \textit{universal} is a shared partition of the feature axis, so each sparse code and its
dimension split as
\begin{equation}
     \boldsymbol{z}^M_{i, \ell} \;=\; [\, \boldsymbol{u}^M_{i, \ell} \,;\, \boldsymbol{s}^M_{i, \ell} \,], \qquad d_\text{feat} \;=\; d_\text{univ} + d_\text{spec},
\end{equation}
where the universal slice $\boldsymbol{u}^M_{i, \ell} \in \mathbb{R}^{d_\text{univ}}$ has indices bound across models by training, and the specific slice $\boldsymbol{s}^M_{i, \ell} \in \mathbb{R}^{d_\text{spec}}$ remains private to each model, providing dedicated capacity for content the other model need not represent. Unlike cross-coders \citep{jiralerspong2026cross}, which separate universal and specific content into distinct decoder streams, we keep both within the same decoder to avoid doubling the bank size. 
The methods that encourage universality of these aligned indices stem from two sources: in their \textit{selection} at sparsification time, where joint TopK is applied at the encoder level to align which indices fire, and in the \textit{concept} each decoder represents at those indices, where the hybrid cross-prediction objective pushes the decoder vectors to encode the same thing across models.

\paragraph{Joint TopK: aligning index selection.} At each CLT layer, we stack the universal pre-activations of both models over a batch as $\widetilde{\boldsymbol{U}}^M_\ell \in \mathbb{R}^{n \times d_\text{univ}}$ (one row per patch token, one column per universal index). We adopt \emph{hard alignment} \citep{nasiri2025sparc}, applying batch-TopK to the summed activations,
\begin{equation}
  \boldsymbol{m}_\ell \;=\; \text{batch-}\mathrm{TopK}\!\left(\sum_M \widetilde{\boldsymbol{U}}^M_\ell\right) \;\in\; \{0, 1\}^{n \times d_\text{univ}}, \qquad \boldsymbol{U}^M_\ell = \widetilde{\boldsymbol{U}}^M_\ell \odot \boldsymbol{m}_\ell.
\end{equation}
A single binary mask gates both models, keeping the same (patch, index) positions active in each while preserving native magnitudes, while the specific slice $\boldsymbol{S}^M_\ell$ is sparsified independently per model with its own batch-TopK. 

\subsubsection{\algname{} Training}\label{sec:training}
\paragraph{Hybrid cross-prediction: Aligning what universal indices represent.} 
Joint TopK aligns index \emph{selection} but not index \emph{meaning}: $\boldsymbol{D}^A$ row $f$ and $\boldsymbol{D}^B$ row $f$ are still free to write unrelated directions into their respective residual streams. To guide the two decoder banks into learning consistent readouts of each universal index (Fig.~\ref{fig:method_fig}b), for each ordered pair $A \to B$ we form a hybrid code from the source's universal slice and the target's specific slice, and train against the target's MLP output through the target decoder bank:

\begin{equation}
  \mathcal{L}^{A \to B}_\text{cross} \;=\; \sum_w \big\|\widehat{\boldsymbol{Y}}^{A \to B}_w - \boldsymbol{Y}^B_w\big\|_F^2 \;+\; \lambda_\text{aux}\, \mathcal{L}^{A \to B}_\text{aux},
\end{equation}
where $\widehat{\boldsymbol{Y}}^{A \to B}_w$ is the reconstruction of $\boldsymbol{Y}^B_w$ from $[\,\boldsymbol{U}^A_s\,;\,\boldsymbol{S}^B_s\,]$ through $\{\boldsymbol{D}^B_{s, w}\}$, with the $B \to A$ cross-reconstruction defined analogously. Only the universal slice is shared across models, so cross-model alignment acts only on universal features, while the target-specific slice captures residual variation unique to model $B$. Alternatively, a naive variant feeding the \emph{full} sparse code through the target's bank would implicitly force specific indices to cross-align, undoing the partition. To stop the target-specific slice from self-absorbing the alignment gradient meant for the universal slice, we anneal a per-layer Bernoulli dropout on $\boldsymbol{S}^B_s$ during training (full schedule in \S\ref{sec:appendix:training}).

\paragraph{End-to-end faithfulness and total objective.} Self-reconstruction and cross-prediction both match per-layer MLP outputs; following \citet{braun2024identifying, ameisen2025circuit}, we add an end-to-end term that keeps the full CLT-substituted forward pass faithful to the frozen base classifier,
\begin{equation}
  \mathcal{L}^M_\text{e2e} \;=\; \mathrm{KL}\big(\boldsymbol{p}^M_\text{base}\,\big\|\,\boldsymbol{p}^M_\text{e2e}\big),
\end{equation}
with $\boldsymbol{p}^M_\text{base}, \boldsymbol{p}^M_\text{e2e}$ the softmax distributions from the frozen ViT and CLT-in-the-loop passes; the shared head architecture makes this a single softmax-KL form across all pairs. The overall objective is given by,
\begin{equation}
  \mathcal{L} \;=\; \sum_M \mathcal{L}^M_\text{self} \;+\; \lambda_\text{cross}\!\!\sum_{A \ne B}\!\! \mathcal{L}^{A \to B}_\text{cross} \;+\; \lambda_\text{e2e} \sum_M \mathcal{L}^M_\text{e2e},
\end{equation}
where $\lambda_\text{cross}$ and $\lambda_\text{e2e}$ are scalar hyperparameters.

\section{Experimental Results}
\label{sec:experiments}

\begin{figure*}[t!]
  \centering
  \includegraphics[width=0.95\textwidth]{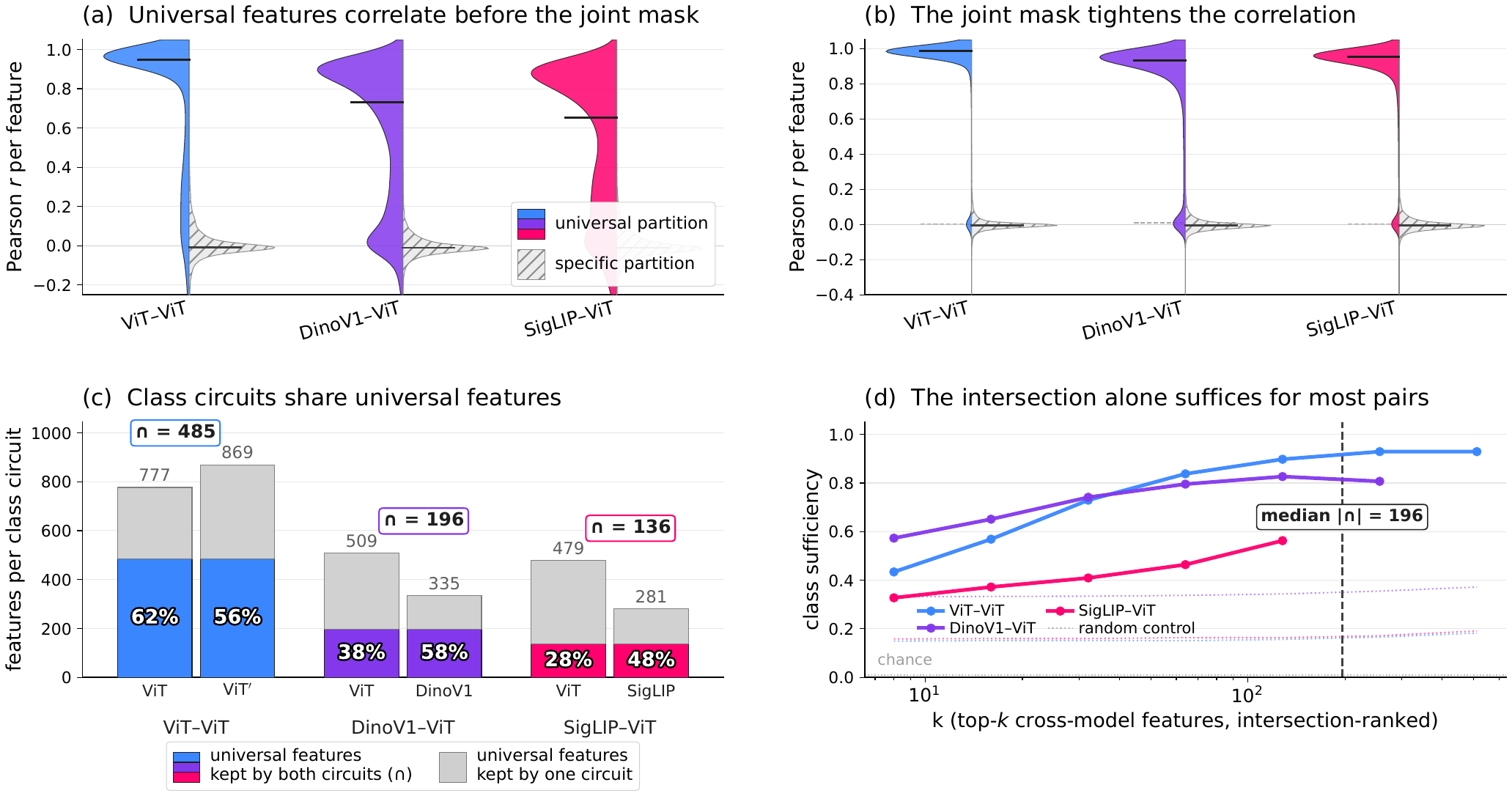}%
  \caption{\textbf{Cross-model alignment and circuit overlap across increasingly divergent model pairs on ImageNet-100.} (a) Correlation across test images of each feature's patch-averaged activation in the two models, measured before the joint mask is applied, for the universal partition (left half of each violin) and the specific partition (right half). (b) The same correlation after the joint mask. Black bars mark medians and the dashed line a permutation null. (c) Universal features per class circuit for each model, with the features both circuits keep at the base of each bar. Percentages give that shared set as a fraction of each model's circuit, and $\cap$ is the intersection size. (d) Per-class sufficiency of the top-$k$ shared features, ranked by combined attribution, against random universal features of the same size. The dashed line marks the median intersection size from (c). Circuits are built on the training split and evaluated on the test split.}
       \vspace{-15pt}
  \label{fig:tiered-alignment}
\end{figure*}

Across pairs whose training recipes and data increasingly differ, we ask whether models share circuitry (\S\ref{sec:exp:circuits}), whether the shared circuitry is sufficient for classification (\S\ref{sec:exp:sufficiency}), and whether shared features respond to the same inputs in both models (\S\ref{sec:exp:alignment}), the alignment that allows two independently built circuits to select the same features.

\paragraph{Implementation details.} We evaluate Universal Circuits on three pairs of vision transformers, each anchored on a supervised ViT \citep{dosovitskiy2020image} and spanning a successively wider training axis: ViT--ViT (same architecture and recipe, different run), DinoV1--ViT \citep{caron2021emerging} (same architecture and ImageNet data, self-supervised vs supervised), and SigLIP--ViT \citep{zhai2023sigmoid} (same architecture, image--text contrastive vs supervised, different data). All backbones come from \texttt{timm} \citep{rw2019timm}. The three pairs share a single \algname{} configuration (Table~\ref{tab:appendix:hparams}), replacing MLPs in the last six blocks. We train a separate \algname{} for each pair on ImageNet-100 \citep{tian2020contrastive}, a 100-class subset of ImageNet, and on STL10 \citep{pmlr_v15_coates11a} (10 classes, $96 \to 224$ bicubic). In each model, we extract per-image attribution circuits via Neumann-series indirect-influence pruning \citep{ameisen2025circuit} and take their union over $100$ training images per class to form a class-level circuit (\S\ref{sec:appendix:class-circuits}). The \emph{intersection} of a pair is the set of universal features kept by both models' class-level circuits. All circuits are evaluated on the held-out test split, $5000$ images for ImageNet-100 and $8000$ for STL10.

\begin{figure}[t]
    \centering
    \includegraphics[width=\linewidth]{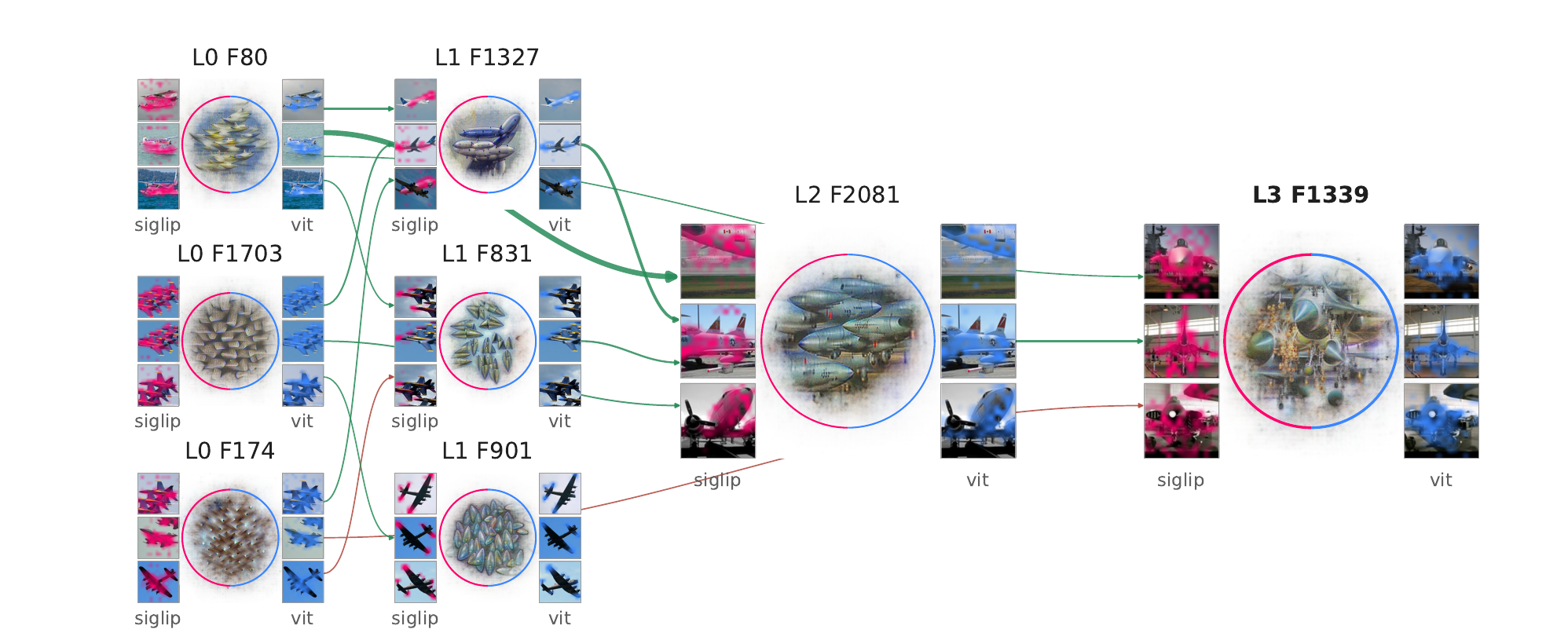}%
    \caption{\textbf{Qualitative results of cross-model circuits.} We discover functional, class-specific circuits shared between pairs of vision models: SigLIP (pink) versus ViT (blue) for the \emph{plane} class. Because both models were trained on distributions more granular than STL10, the circuit contains sub-class concepts (e.g., military aircraft) built from lower-level shape and texture features at earlier layers.}
         \vspace{-17pt}
    \label{fig:qualitative_results}
\end{figure}

\subsection{How much circuitry do models share?}
\label{sec:exp:circuits}

Cross-model circuits are visualized with per-concept activation heatmaps for encoder alignment, and joint activation-maximization images exciting paired decoder entries across models for decoder alignment (\S\ref{sec:appendix:MACO}). Figure~\ref{fig:qualitative_results} shows qualitative \algname{} results for SigLIP--ViT, revealing hierarchically composed cross-model circuits in which low-level shape and texture detectors at early layers compose into class- and sub-class-discriminating concepts at later layers, such as military-aircraft sub-types.

\paragraph{Shared features.} Every pair shares a substantial set of circuit features, and the shared set shrinks as training objectives and data diverge. Figure~\ref{fig:tiered-alignment}c shows each pair's two class-circuit sizes on the universal partition as twin bars, with the cross-model intersection at the base. The intersection shrinks with each more divergent pair, from $485$ universal features per class on ViT--ViT to $136$ on SigLIP--ViT, and feature Jaccard, the size of the intersection divided by the size of the union of the two circuits' universal features, falls from $0.42$ on ViT--ViT to $0.21$ on SigLIP--ViT. As the models diverge, the intersection also makes up a different share of each model's circuit. On SigLIP--ViT, the shared features make up $48\%$ of the universal features in SigLIP's circuit but only $28\%$ of those in ViT's, because SigLIP's circuit keeps fewer universal features. As models diverge, each draws more of its circuit from its own model-specific slice. DinoV1 and SigLIP draw more than their ViT partners, and SigLIP draws $75\%$ of its circuit from its specific slice against $57\%$ for ViT  (Table~\ref{tab:appendix:absolute}). 

The two circuits in a pair are extracted independently. Joint top-$k$ is applied only during training, so each circuit is computed from its own model's feature activations, without the partner model, and its features are ranked by that model's attribution magnitudes. The intersection therefore reflects \emph{convergent, independent} selection rather than overlap forced by joint top-$k$.

The earliest CLT layer holds the largest share of the intersection for every pair (\S\ref{sec:appendix:per-layer}). Controlling for circuit size at each layer, agreement stays roughly constant with depth on ViT--ViT and declines with depth on DinoV1--ViT and SigLIP--ViT.

\begin{table}[t]
  \centering
  \caption{\textbf{Cross-model edge and path agreement.} Edge and path Jaccard ($J$)
  are percentages, with rewired controls in parentheses. Rewiring
  preserves shared nodes and per-layer edge counts. Sign is the percentage of shared edges whose attribution has the same sign in both models. Chance is $52$--$57\%$, since attributions skew positive in both models. $r$ is the Pearson correlation of their signed attribution weights.}
  \label{tab:edge-path-agreement}
  \small
  \setlength{\tabcolsep}{4pt}
  \begin{tabular}{@{}lcccccccc@{}}
    \toprule
    & \multicolumn{4}{c}{STL10}
    & \multicolumn{4}{c}{ImageNet-100} \\
    \cmidrule(lr){2-5}\cmidrule(lr){6-9}
    Pair & Edge $J$ & Path $J$ & Sign & $r$
         & Edge $J$ & Path $J$ & Sign & $r$ \\
    \midrule
    ViT--ViT
      & 34.2 (8.9) & 42 (10) & 78.5 & 0.60
      & 43.9 (14.4) & 54 (20) & 77.9 & 0.71 \\
    DinoV1--ViT
      & 24.7 (6.6) & 31 (16) & 67.1 & 0.50
      & 26.6 (9.3) & 41 (28) & 71.0 & 0.45 \\
    SigLIP--ViT
      & 25.1 (7.8) & 49 (33) & 67.5 & 0.38
      & 25.2 (11.1) & 57 (42) & 65.3 & 0.41 \\
    \bottomrule
  \end{tabular}
\end{table}

\paragraph{Shared wiring.} Shared features need not imply shared wiring. We therefore compare edges in class circuits and complete source-to-logit paths in matched
per-image circuits, restricting both analyses to features retained by
both models (Table~\ref{tab:edge-path-agreement}). To test whether
sharing those features alone explains the overlap, we randomly rewire
one model's edges among the same features while preserving per-layer
edge counts. Edge and path Jaccard exceed these controls for all three
pairs on both datasets, so agreement extends beyond isolated edges to
complete routes. Where edges match, signs agree in $65$--$79\%$ of
cases. Their attribution weights correlate at $r = 0.38$--$0.71$, compared with at most $0.07$ after random rewiring. Shared edges are also concentrated among the edges with the highest attribution. Among the top $10\%$ of edges by attribution magnitude, agreement reaches $3$--$7\times$ the rewired baseline (Fig.~\ref{fig:appendix:edge-attribution}), and within the shared features, most of DinoV1's and SigLIP's edge attribution lies on edges that ViT's circuit also contains (\S\ref{sec:appendix:edge-path}).

\subsection{Are shared features sufficient for classification?}
\label{sec:exp:sufficiency}

Overlap alone does not tell us whether the shared features matter. To test
whether they are \textit{sufficient} for classification, we restrict each
pruned class circuit to its top-$k$ intersection features (ranked by combined
cross-model attribution), ablate everything else in a masked forward pass, and
measure per-class ImageNet-100 test accuracy
(Figure~\ref{fig:tiered-alignment}d). In nearly all pairs, \textit{the intersection
alone recovers most of what the full class circuit achieves}, reaching
$78$--$99\%$ of its per-class accuracy (mean $90\%$) and far outperforming
random subsets of the universal partition. This holds even as the intersection shrinks as model pairs diverge, from $485$ to $136$ features per class. The one exception is the SigLIP side of the SigLIP--ViT pair. 

On SigLIP--ViT, the same $136$ shared features that recover $78\%$ of ViT's
per-class accuracy recover only $31\%$ of SigLIP's. 
The missing accuracy lies in SigLIP's model-specific features. Adding its own
specific features back to the intersection raises SigLIP from $27\%$ to
$81\%$, recovering almost all of the gap to its full circuit ($86\%$), while
the universal features that only SigLIP's circuit kept account for the last
few points. STL10 shows how this depends on class granularity. Where
ImageNet-100 splits dogs into nineteen breeds, STL10 has a single dog class. In the latter setting, the intersection alone recovers $83\%$ of SigLIP's full circuit. SigLIP and ViT share the concepts in both settings, but for fine-grained distinctions SigLIP relies far more on features of its own, the kind of divergence Universal Circuits are meant to surface. We report absolute accuracies on both datasets, together with the effect of adding features back to the intersection, in \S\ref{sec:appendix:absolute-accuracies}.

We next test the universal features outside the intersection (\S\ref{sec:appendix:pool-membership}). Universal features kept only by the partner's circuit classify close to randomly chosen universal features in both models of ViT--ViT and DinoV1--ViT, and in ViT within SigLIP--ViT. SigLIP, whose circuit draws most heavily on its model-specific slice, is the exception. There, the features only ViT keeps remain functionally relevant to SigLIP, classifying above random but below an equal number of features from the intersection. The model-specific slice also matters more as the pair diverges, and on SigLIP--ViT each model's specific features alone classify better than the intersection.

The two independently built circuits therefore converge on a small set of shared features.
This intersection alone is enough to classify in every pair, with the
exception of SigLIP in SigLIP--ViT on ImageNet-100, where the missing
computation lives in the model-specific slice.  We next test directly whether the shared features both circuits select fire on the same images with correlated magnitude. %

\subsection{Do shared features fire and scale together across models?}
\label{sec:exp:alignment}

Both models' circuits keep a common set of universal features, and that set is sufficient for classification. We next ask whether shared features mean the same thing in both models. If they do, each should respond to the same images in both, which we test by correlating, for each universal feature, its patch-averaged activation in the two models across the $5000$ ImageNet-100 test images. Because a single joint TopK mask selects the active universal features in both models, some agreement after masking is built in by construction. We therefore first measure the correlation on encoder pre-activations, before the mask is applied (Fig.~\ref{fig:tiered-alignment}a). The model-specific partition serves as a control, since it passes through the same encoders but is never jointly masked.

Before any masking, universal slots are already strongly correlated across
models, with medians of $0.95$ on ViT--ViT, $0.73$ on DinoV1--ViT and $0.65$
on SigLIP--ViT. Alignment weakens as the pair diverges, but it stays far from
the specific partition, which sits at zero on every pair. After masking, the same measurement tightens to medians of $0.93$--$0.99$ (Fig.~\ref{fig:tiered-alignment}b), while the specific partition stays at its permutation null. The mask improves the alignment, but most of it is present beforehand, with the mean pre-mask correlation reaching $61$--$78\%$ of its post-mask value. STL10 shows the same pattern, at $69$--$91\%$ (Table~\ref{tab:appendix:premask-retention}). In both measurements the distributions are left-skewed, with most universal features tightly aligned and a smaller tail that is not.

Together, these checks show that the universal features are aligned on both datasets (Table~\ref{tab:appendix:premask-retention}). The same features respond to the same images, and this holds before the shared mask is applied. This alignment is what allows the two circuits to select the same features. Removing cross-prediction from training removes the alignment and reduces the share of each circuit kept by both models from $47$--$68\%$ to $11$--$16\%$ (\S\ref{sec:appendix:ablations}). It also makes a probe trained on one model's universal features meaningful when applied to the other's, the basis of the application we turn to next.

\begin{figure}[t!]
  \centering
  \includegraphics[width=0.95\linewidth]{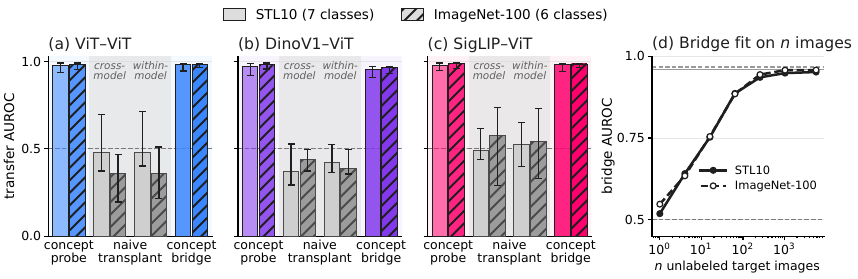}%
       \vspace{-7pt}
\caption{\textbf{Concept-space probe transplantation across increasingly divergent model pairs.} (a--c) A probe for a held-out VOC class trained on one model's universal features transfers to the other model's (concept probe) about as well as one trained on the target (Table~\ref{tab:appendix:transfer-summary}). Composing the probe with the decoder columns (naive transplant) fails both across and within models, while the concept bridge turns the probe into a residual-stream direction that matches its accuracy. Bars show the median AUROC over classes and both directions, and whiskers the interquartile range. Solid bars are STL10 and hatched bars ImageNet-100 CLTs. (d) Concept bridge AUROC when fit on $n$ unlabeled target images, averaged over pairs, classes and directions. Grey lines mark the concept probe it starts from (solid STL10, dashed ImageNet-100), and the dashed line chance. Protocol in \S\ref{sec:appendix:voc-person}.}
       \vspace{-15pt}
  \label{fig:concept-bridge}
\end{figure}

\section{Application: Probe Transplantation}
\label{sec:method:bridge}

\paragraph{Concept-space probe.}
Let $\bar{\boldsymbol{u}}^M_{i,\ell} \in \mathbb{R}^{d_\text{univ}}$ denote the mean-pooled universal slice of model $M$ at CLT layer $\ell$ for image $i$, taken at the deepest layer $\ell^\star$ unless noted. Given a build set with binary labels $y_i\in\{0,1\}$ for a held-out class, we train a linear probe $\boldsymbol{\alpha} \in \mathbb{R}^{d_\text{univ}}$ on model $A$ by minimizing class-balanced binary cross-entropy on the logits $(\bar{\boldsymbol{u}}^A_{i,\ell})^\top \boldsymbol{\alpha}$. Transfer then amounts to applying the same probe to $\bar{\boldsymbol{u}}^B_{i,\ell}$ under the same joint encoding, since joint TopK binds each coordinate of $\boldsymbol{\alpha}$ to the same universal feature index in both models, while cross-prediction encourages those shared coordinates to encode aligned per-image semantics.

\paragraph{Results.}
\label{sec:exp:application}
We test whether a probe trained on one model's universal features transfers to the other model's universal features, using one-vs-rest probes for held-out VOC 2012 classes \citep{Everingham10}, none of which appear among the CLT's training labels (seven for STL10 and six for ImageNet-100), applied in both directions. On every pair and both datasets, a probe trained on one model reads the concept from the other model's universal features about as well as a probe trained on that model directly (median AUROC $0.97$--$0.99$ against $0.98$--$0.99$; Fig.~\ref{fig:concept-bridge}, left bars, and Table~\ref{tab:appendix:transfer-summary}). This depends on the alignment UC learns. With independently trained CLTs of the same capacity, the same probes fall to chance ($0.43$--$0.49$), even though a probe trained on the target CLT's own features recognizes the held-out VOC classes at $0.96$--$0.99$ AUROC (Table~\ref{tab:appendix:transfer-summary}).

Extracting a circuit for a transferred class requires a residual-stream readout, a head row that the circuit-extraction pipeline of \S\ref{sec:appendix:clt-recap} can take gradients through. The natural construction, composing the probe with the universal-slice decoder columns, fails on every pair and even within a single model ($0.36$--$0.58$; Fig.~\ref{fig:concept-bridge}, middle bars), because the post-final-LN residual mixes pre-MLP content, cross-layer reconstructions and unmodeled error that decoder composition does not control. The concept bridge (\S\ref{sec:appendix:bridge}) instead fits the residual direction that tracks the concept score, by ridge regression on unlabeled target images. It recovers the concept-space performance on every pair ($0.95$--$0.99$; Fig.~\ref{fig:concept-bridge}, right bars) and needs only a few hundred unlabeled images to do so (Fig.~\ref{fig:concept-bridge}d). Appendix Fig.~\ref{fig:probe_transplant} shows the circuit obtained by transferring the \emph{person} probe from ViT to SigLIP, where both models build up the concept similarly, with early-layer face detectors composing into hair and clothing features that converge on person. We give the full protocol, per-class results and diagnostic subsets that rule out training-class shortcuts in \S\ref{sec:appendix:voc-person}.

\paragraph{Robustness to the joint mask.}
The transfer also holds without the joint mask. Applied to each model's unmasked features, computed from that model alone, the same probes transfer at $0.95$--$0.97$ AUROC at the middle CLT layers on every pair and both datasets (Fig.~\ref{fig:layerwise-transplant}). Unmasked transfer falls only in the final layers of the more distant pairs ($0.62$--$0.75$ at the final layer), where the per-layer agreement between the two models' circuits also drops (\S\ref{sec:appendix:per-layer}).

\section{Conclusion}
\label{sec:conclusion}
We introduced \algname{}, a framework for discovering shared and model-specific multi-layer circuits between pairs of trained models. Our experiments revealed three findings. First, across pairs of ViT, DinoV1, and SigLIP, a small set of universal features per class (136--485) recovers 78--99\% of full-circuit classification accuracy on ImageNet-100 in both models of every pair, with the SigLIP side of SigLIP--ViT as the one exception.  Second, beyond this set the picture is graded, with the remaining universal features less functionally relevant and model-specific features increasingly relevant as the models diverge. Third, the aligned universal features support probe transplantation, where a probe trained on one model for an unseen class transfers to the other at 0.97--0.99 AUROC.
Altogether, \algname{} provides a practical tool for circuit-level cross-model comparison, showing that vision transformers across distinct training recipes converge on a small functionally important core of multi-layer circuitry that can be measured and partially reused across models.

\paragraph{Limitations.}\label{sec:limitations}Our evaluation covers image classification with vision transformers, and language, multimodal, and dense-prediction settings remain to be validated. We evaluate one model pair per level of divergence, so trends across levels are based on three pairs. We compare circuits by both features and edges, but our interventions ablate features only, since an edge is not a component that can be masked directly. Finally, \algname{} inherits the limitations of CLTs \citep{ameisen2025circuit}. They replace only MLP modules, leaving attention-mediated computation outside the circuit graph, and their reconstruction of MLP outputs is imperfect, leaving a fidelity gap with the base model.

\begin{ack}
This work was completed with support from the Vector Institute, and was funded in part by the Canada First Research Excellence Fund (CFREF) for the Vision: Science to Applications (VISTA) program (K.G.D., H.T.), the NSERC Discovery Grant program (K.G.D.), and the Ontario Graduate Scholarship (H.T.). M.K. and T.F. are employed by Goodfire AI. The authors declare no other competing interests.
\end{ack}

\bibliographystyle{plainnat}
\bibliography{merged} %

\newpage
\appendix

\section{Additional Details}

\subsection{Additional Qualitative Results}
\label{sec:appendix:qualitative-results}
\begin{figure}[h]
    \centering
    \includegraphics[width=\linewidth]{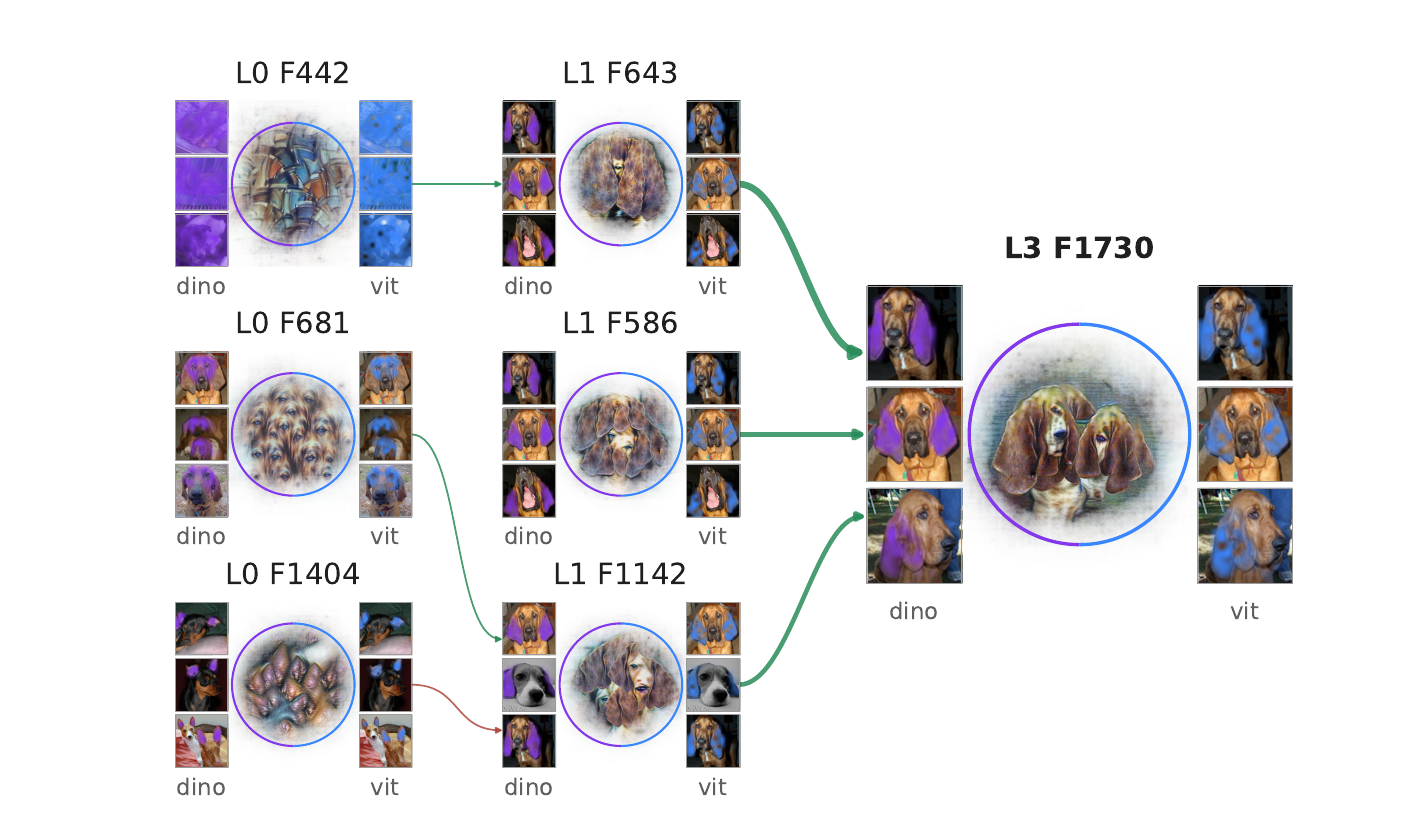}%
    
    \vspace{0.5em}
    
    \includegraphics[width=\linewidth]{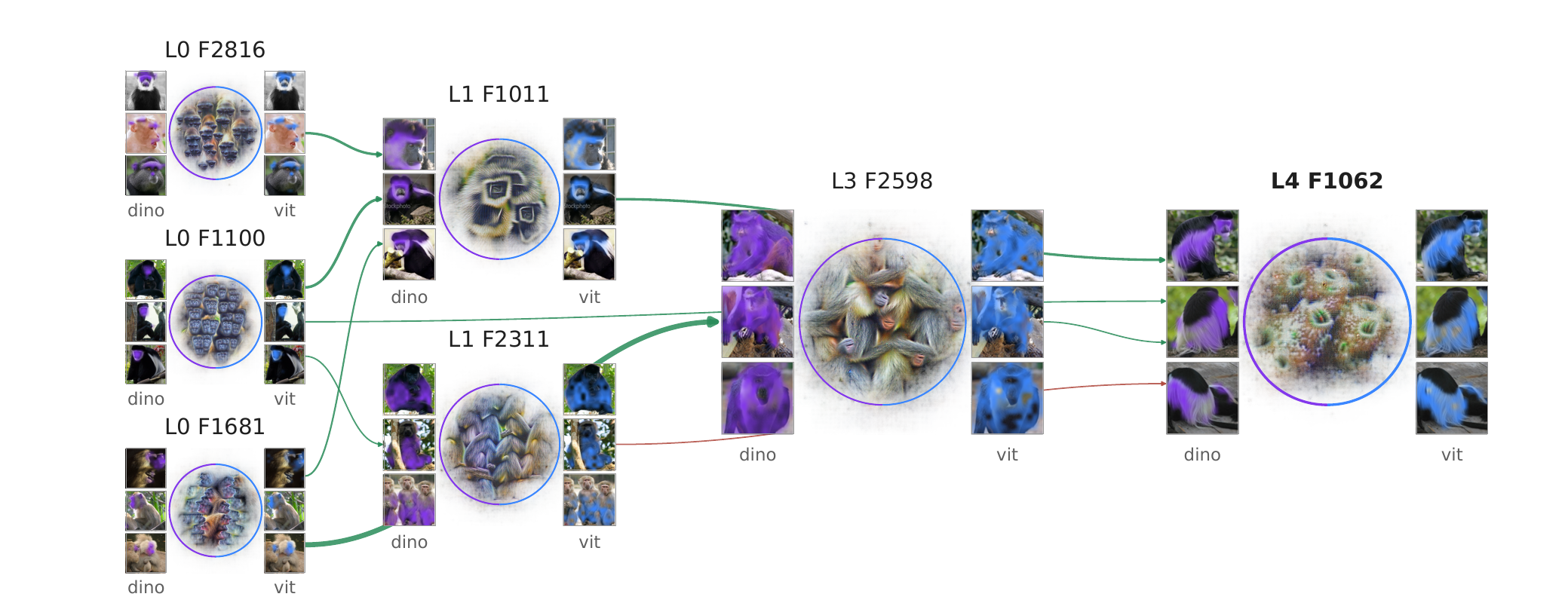}%
    
    \caption{\textbf{Qualitative results of cross-model class circuits for DinoV1--ViT.} We visualize a dog (top) and monkey (bottom) sub-circuit present in both DinoV1 and ViT. In the dog sub-circuit, the models isolate floppy ears for a particular breed of dog. This is evident in the way  node L0 F1404, a feature for pointy ears, actively suppresses a downstream feature for floppy ear L1 F1142. In the monkey sub-circuit we find a rare optimization artifact for the decoder direction in L4 F1062 which fails to recover coherent structure that reflects the associated heatmaps.}
    \label{fig:app-qualitative-results-dino}
\end{figure}

\begin{figure}[t]
    \centering
    \includegraphics[width=\linewidth]{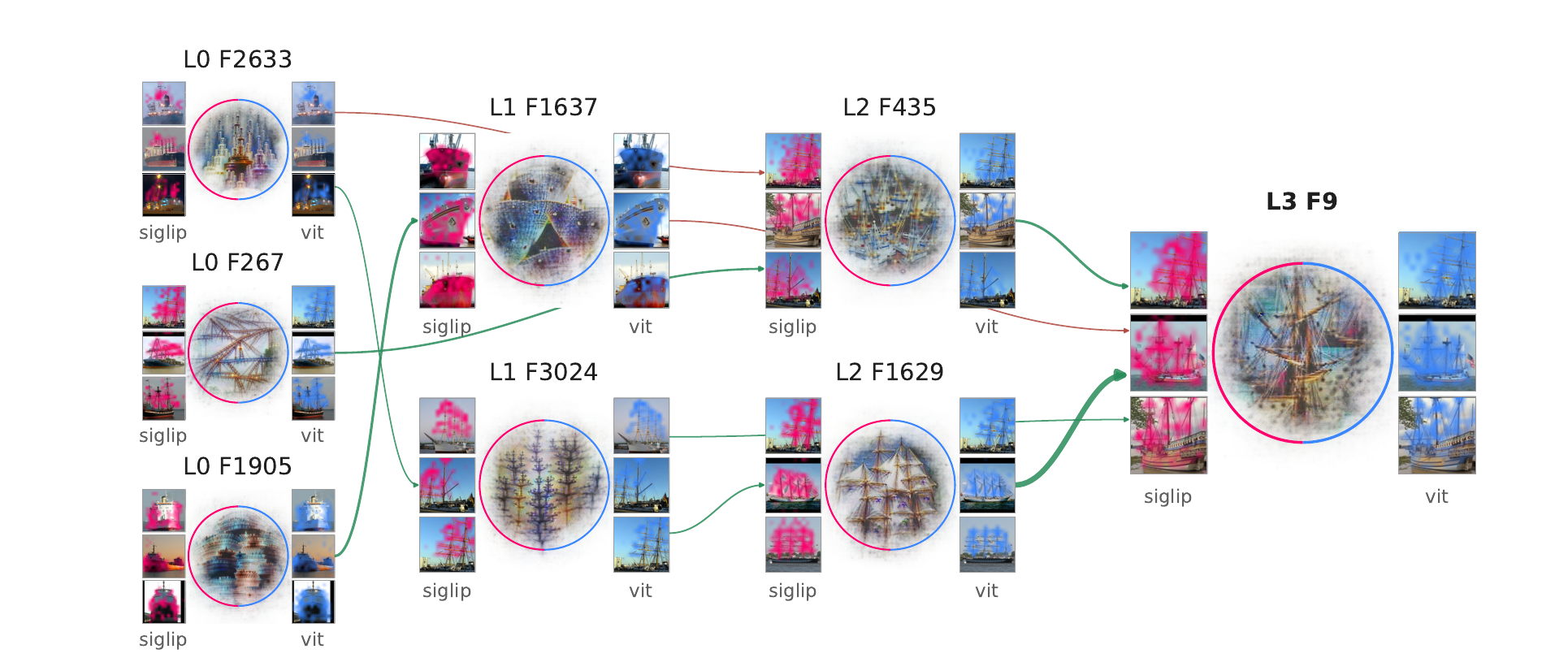}%
    
    \vspace{0.5em}
    
    \includegraphics[width=\linewidth]{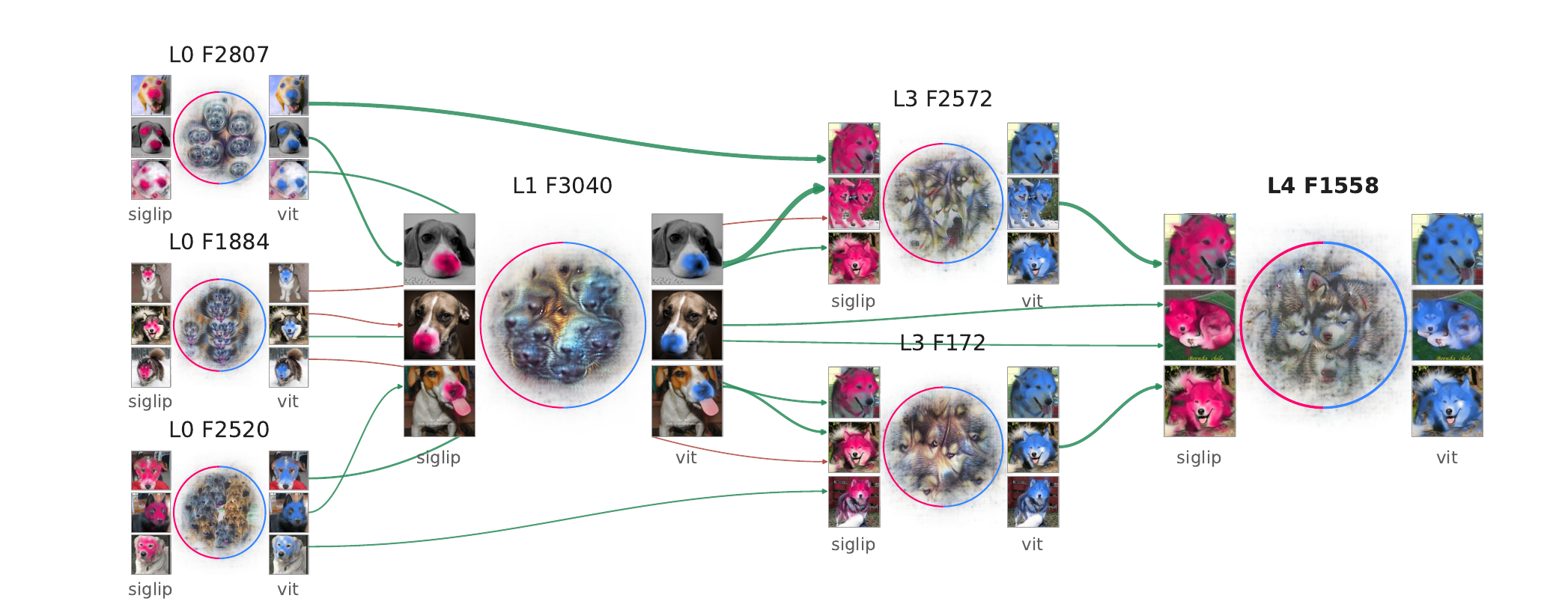}%
    \caption{\textbf{Qualitative results of cross-model class circuits for SigLIP-ViT.} We show examples of class-level cross-model sub-circuits for the class ship (top) and dog (bottom). In the ship circuit, early nodes attempt to differentiate particular classes of ships, identifying modern exhaust pipes and cargo hulls which negatively attribute (red arrow) alongside positively attributing masts which compose to identify ships with open sails. In the dog circuit, early features identify facial attributes, beginning with features for round shapes like eyes and nose which are used to compose huskies in later layers.}
    \label{fig:app-qualitative-results-siglip}
\end{figure}

Figures~\ref{fig:app-qualitative-results-dino} and~\ref{fig:app-qualitative-results-siglip} show additional sub-circuits from the intersection for DinoV1--ViT (dog and monkey) and SigLIP--ViT (ship and dog) on STL10. In each sub-circuit, low-level shape detectors compose into progressively larger and more abstract features. For the animal classes, early layers contain class-specific eye, face and ear detectors that build up to features for the whole animal. For readability, each sub-circuit shows only the three nodes per layer with the largest attribution to the final node. Feature labels use CLT layer indices, so layer $0$ replaces the MLP of block $6$ of the base model.

\subsection{Application Details}
\label{sec:appendix:voc-person}

\paragraph{Held-out classes.} We evaluate probe transfer on PASCAL VOC 2012 \citep{Everingham10} classes absent from each CLT's training labels, audited by hand against the label set. STL10 CLTs use seven (bus, cow, person, potted plant, sheep, sofa, train), and ImageNet-100 CLTs use the same classes without person, because several ImageNet-100 classes mostly show people. Probes are trained on VOC train ($5717$ images) and scored on VOC val by one-vs-rest AUROC. STL10 CLTs see VOC images downsampled to $96 \times 96$ and upsampled to $224$, matching their training resolution, and ImageNet-100 CLTs see them at native resolution.

\paragraph{Probes and transfer.} For each class and source model, we train one linear probe without bias on the mean-pooled universal features at the deepest CLT layer, minimizing class-balanced binary cross-entropy with AdamW ($80$ epochs, learning rate $10^{-2}$, weight decay $10^{-4}$). We apply this probe unchanged to the target model's universal features, and the naive readout and the concept bridge below start from the same probe. We compare against a probe trained directly on the target model. We report medians over classes and both transfer directions (Table~\ref{tab:appendix:transfer-summary}), and Table~\ref{tab:appendix:per-class-transfer} reports each class.

\paragraph{Controls.} As a control, we subtract the probe's mean weight and shuffle its feature indices before applying it (20 draws). The control sits at chance on every pair and both datasets (median $0.47$--$0.51$), far below transfer. Without centering, shuffling preserves the mean weight, which correlates with overall activation level and lifts the control slightly above chance on ImageNet-100.

\paragraph{Diagnostic tiers.} VOC images often contain objects from the CLT's training classes alongside the held-out class, which could let a probe succeed by detecting training-class content. We therefore build two tiers for each held-out class. In the clean tier, positives contain only the held-out class and negatives contain no training-class object. In the hard tier, both positives and negatives contain a training-class object, so their presence cannot separate the two. Each tier is balanced by randomly subsampling the larger side, separately for the training and test splits, and requires at least $20$ positives per split. Transfer remains high on the hard tier, at $0.89$--$0.96$ AUROC (Table~\ref{tab:appendix:transfer-summary}).

\begin{table}[H]
  \centering
  \caption{\textbf{Probe transfer and controls.} Median AUROC over held-out classes and both transfer directions, at the deepest CLT layer under the joint encoding. The permutation control shuffles the probe's feature indices after subtracting its mean weight.}
  \label{tab:appendix:transfer-summary}
  \small
  \begin{tabular}{@{}l cccccc@{}}
    \toprule
    Pair & Transfer & \begin{tabular}[b]{@{}c@{}}Target-\\trained\end{tabular} & Permutation & \begin{tabular}[b]{@{}c@{}}Independent\\CLTs\end{tabular} & \begin{tabular}[b]{@{}c@{}}Clean\\tier\end{tabular} & \begin{tabular}[b]{@{}c@{}}Hard\\tier\end{tabular} \\
    \midrule
    \multicolumn{7}{@{}l}{\textit{STL10}} \\
    ViT--ViT     & $0.98$ & $0.98$ & $0.49$ & -- & $0.99$ & $0.92$ \\
    DinoV1--ViT  & $0.97$ & $0.98$ & $0.50$ & $0.46$ & $0.99$ & $0.89$ \\
    SigLIP--ViT  & $0.98$ & $0.98$ & $0.51$ & $0.43$ & $1.00$ & $0.93$ \\
    \midrule
    \multicolumn{7}{@{}l}{\textit{ImageNet-100}} \\
    ViT--ViT     & $0.98$ & $0.99$ & $0.49$ & -- & $1.00$ & $0.95$ \\
    DinoV1--ViT  & $0.98$ & $0.99$ & $0.47$ & $0.48$ & $1.00$ & $0.93$ \\
    SigLIP--ViT  & $0.99$ & $0.99$ & $0.50$ & $0.49$ & $1.00$ & $0.96$ \\
    \bottomrule
  \end{tabular}
  \par\smallskip
  {\footnotesize No independent CLTs were trained for ViT--ViT. Probes trained on each independent CLT's own target features reach $0.96$--$0.99$. The STL10 hard tier covers four of seven classes, as cow, sheep and train have fewer than $20$ positives.}
\end{table}

\begin{table}[H]
  \centering
  \caption{\textbf{Probe transfer by held-out class.} Transfer AUROC, mean over both directions, with the permutation control (mean-centered weights) in parentheses.}
  \label{tab:appendix:per-class-transfer}
  \small
  \setlength{\tabcolsep}{3pt}
  \begin{tabular}{@{}l ccc ccc@{}}
    \toprule
    & \multicolumn{3}{c}{STL10} & \multicolumn{3}{c}{ImageNet-100} \\
    \cmidrule(lr){2-4}\cmidrule(l){5-7}
    Class & ViT--ViT & DinoV1--ViT & SigLIP--ViT & ViT--ViT & DinoV1--ViT & SigLIP--ViT \\
    \midrule
    bus          & $0.98$ (0.52) & $0.97$ (0.49) & $0.98$ (0.52) & $0.98$ (0.50) & $0.98$ (0.43) & $0.98$ (0.49) \\
    cow          & $0.99$ (0.49) & $0.99$ (0.50) & $0.99$ (0.51) & $0.99$ (0.44) & $0.99$ (0.47) & $0.99$ (0.51) \\
    person       & $0.93$ (0.51) & $0.91$ (0.49) & $0.95$ (0.49) & -- & -- & -- \\
    potted plant & $0.89$ (0.48) & $0.87$ (0.49) & $0.91$ (0.52) & $0.90$ (0.49) & $0.88$ (0.49) & $0.89$ (0.51) \\
    sheep        & $0.99$ (0.47) & $0.98$ (0.51) & $0.99$ (0.45) & $0.99$ (0.51) & $0.98$ (0.42) & $0.99$ (0.47) \\
    sofa         & $0.95$ (0.51) & $0.94$ (0.52) & $0.95$ (0.52) & $0.95$ (0.49) & $0.96$ (0.55) & $0.95$ (0.52) \\
    train        & $1.00$ (0.46) & $0.99$ (0.51) & $0.99$ (0.50) & $1.00$ (0.51) & $0.99$ (0.47) & $0.99$ (0.45) \\
    \bottomrule
  \end{tabular}
  \par\smallskip
  {\footnotesize Person is not held out for ImageNet-100, as several ImageNet-100 classes mostly show people.}
\end{table}

\begin{figure}[t]
    \centering
    \includegraphics[width=\linewidth]{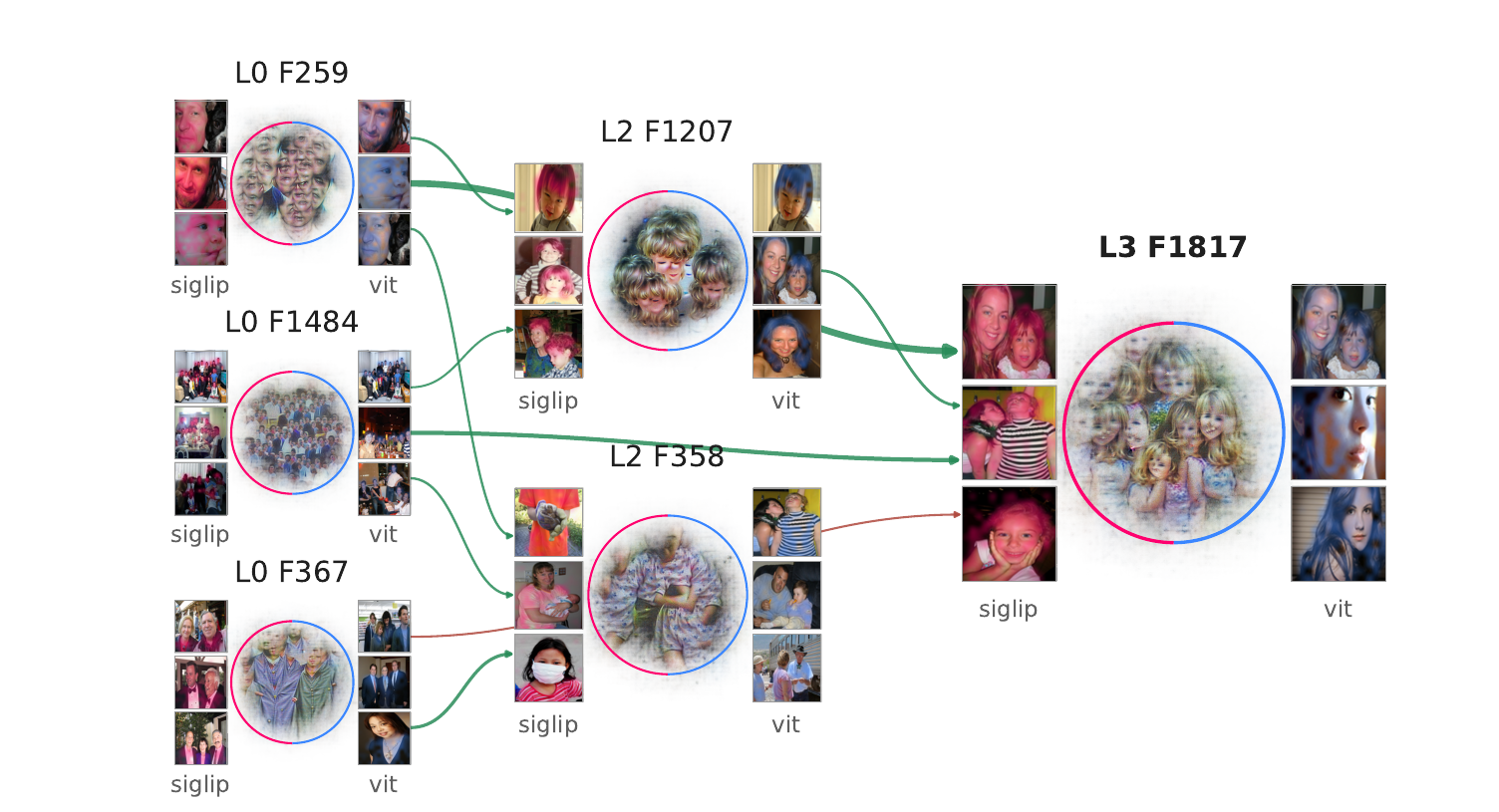}%
     \caption{\textbf{Qualitative visualization of a transplanted cross-model circuit.} We train a concept-space probe representing VOC \texttt{person} on ViT, transfer this probe to SigLIP, and extract a cross-model circuit by fitting a residual-stream direction with the concept bridge (\S\ref{sec:appendix:bridge}). Both ViT and SigLIP compose a sub-circuit for representing people which involves identifying faces at different distances (e.g., distant groups versus close-ups), and necklines at early layers which later compose into specific hair-types, clothes, and finally groups of people.}
    \label{fig:probe_transplant}
\end{figure}

\paragraph{Naive concept-decoder readout.} \label{sec:appendix:naive-1d} The direct way to express the probe $\boldsymbol{\alpha}$ as a residual-stream direction in target model $M$ is to compose it with $M$'s decoder columns. For each universal feature $f$, we take its cumulative residual-stream contribution at the read-out layer $\ell^\star$, summed over the write layers $w \ge \ell^\star$, weight it by $\alpha_f$, and sum across features,
\begin{equation}
    \boldsymbol{w}^M_\text{naive} \;=\; \sum_f \alpha_f \sum_{w \ge \ell^\star} \boldsymbol{D}^M_{\ell^\star, w}[f, :]^\top \;\in\; \mathbb{R}^{d_\text{model}}.
\end{equation}
This vector replaces a head row in $M$ without any fitting.

\paragraph{Concept bridge.} \label{sec:appendix:bridge} The naive readout loses most of the probe's accuracy (\S\ref{sec:exp:application}), so we fit the readout instead. The transferred probe assigns each image $i$ a score $t^M_i = (\bar{\boldsymbol{u}}^M_i)^\top \boldsymbol{\alpha}$ in model $M$, and we fit the residual-stream direction that best tracks this score,
\begin{equation}
    \boldsymbol{w}^M_\text{bridge} \;=\; \arg\min_{\boldsymbol{w}} \sum_{i} \big( (\boldsymbol{r}^M_i)^\top \boldsymbol{w} - t^M_i \big)^2 + \lambda \|\boldsymbol{w}\|_2^2,
\end{equation}
where $\boldsymbol{r}^M_i \in \mathbb{R}^{d_\text{model}}$ is the mean-pooled post-final-LN residual at $M$'s head. We fit on all $5717$ unlabeled VOC-train images with $\lambda = 1$. For the sample-size curve of Fig.~\ref{fig:concept-bridge}d, we choose $\lambda$ for each $n$ from $\{10^{-2}, \dots, 10^{3}\}$ on $512$ held-out unlabeled images. The fit uses no labels and runs entirely within $M$. Only its regression target depends on the source probe. The resulting $\boldsymbol{w}^M_\text{bridge}$ replaces a head row in the standard circuit-extraction pipeline.

\begin{figure}[H]
    \centering
    \includegraphics[width=\linewidth]{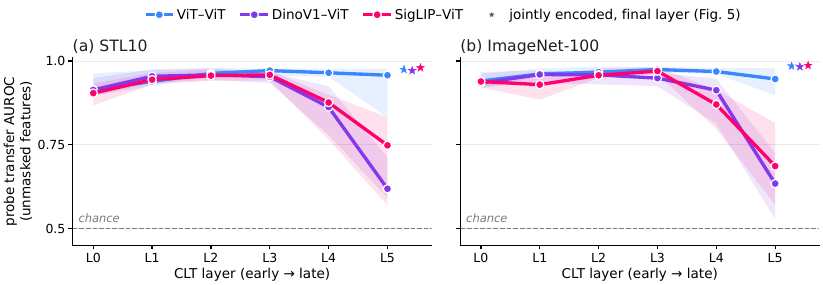}%
    \caption{\textbf{Probe transfer without the joint mask, by layer.} A linear probe for a held-out VOC class is trained on one model's unmasked universal features and applied to the other model's unmasked universal features, with each model encoded on its own, at every CLT layer, for (a) STL10 and (b) ImageNet-100 CLTs. Lines show the median AUROC over held-out classes and both transfer directions, and bands show the interquartile range. Stars mark the jointly encoded result at the final layer from Fig.~\ref{fig:concept-bridge}. Probes trained directly on the target model reach $0.95$--$0.99$ at every layer. Transfer stays close to the jointly encoded result through the middle layers on every pair and falls only in the final layers of the more distant pairs.}
    \label{fig:layerwise-transplant}
\end{figure}

\paragraph{Probe transfer without the joint mask.} \label{sec:appendix:transplant-pre-act} Probe transfer also holds without the joint mask. We repeat the transfer on unmasked features, the universal pre-activations of each model computed from that model alone, at every CLT layer (Fig.~\ref{fig:layerwise-transplant}). Transfer stays at $0.95$--$0.97$ AUROC through the middle layers on every pair and both datasets. It falls only in the final layers of DinoV1--ViT and SigLIP--ViT ($0.62$--$0.75$ at the final layer), where the per-layer agreement between the two models' circuits also declines (\S\ref{sec:appendix:per-layer}).

\subsection{Cross-Layer Transcoders and Attribution-Graph Circuits}
\label{sec:appendix:clt-recap}

We follow the notation of \S\ref{sec:method}, with patch position written as $p$. The pipeline has two stages. The first trains a CLT to reconstruct each MLP block's output from a sparse, cross-layer feature code. The second runs the trained CLT on a single image, builds a directed graph of which features drove the prediction, and prunes that graph to a circuit (\emph{Local replacement model}, \emph{Edge attribution}, \emph{Indirect-influence pruning}). \S\ref{sec:appendix:class-circuits} describes how per-image circuits are merged into class-level circuits and how we evaluate them.

\paragraph{Architecture.} A standard sparse autoencoder reconstructs one layer's activation from a sparse code at that same layer. A cross-layer transcoder \citep{ameisen2025circuit} generalises this construction to a contiguous block range $[L_s, L_e)$ of model $M$, with the additional property that any feature encoded at layer $s$ contributes to the reconstruction at every downstream layer $w \ge s$. This per-source-to-write structure lets the dictionary represent how features compose across layers, and is what circuit extraction operates on later. At every layer $\ell \in [L_s, L_e)$, an encoder $\boldsymbol{E}^M_\ell$ maps the pre-MLP residual into a sparse code $\boldsymbol{z}^M_\ell \in \mathbb{R}^{d_\text{feat}}$, sparsified by batch-top-$k$, which keeps the $nk$ largest activations across a batch of $n$ tokens, $k$ per token on average, and zeroes the rest. At inference, a threshold estimated during training replaces the batch ranking. For each pair $(s, w)$ with $s \le w$, a decoder $\boldsymbol{D}^M_{s, w} \in \mathbb{R}^{d_\text{feat} \times d_\text{model}}$ writes the source-layer code into the reconstruction of the write-layer's MLP output,
\[
  \widehat{\boldsymbol{Y}}^M_w \;=\; \sum_{s \le w} \boldsymbol{Z}^M_s\, \boldsymbol{D}^M_{s, w},
\]
where $\boldsymbol{Z}^M_s$ stacks codes across the batch and $\widehat{\boldsymbol{Y}}^M_w$ is the CLT's estimate of the original MLP output $\boldsymbol{Y}^M_w$. Each row of $\boldsymbol{D}^M_{s, w}$ is the write direction of one feature from layer $s$ into layer $w$, and decoder rows are $L_2$-normalised. Training minimises $\sum_w \|\widehat{\boldsymbol{Y}}^M_w - \boldsymbol{Y}^M_w\|_F^2$ together with the top-$k$ auxiliary term $\mathcal{L}^M_\text{aux}$ that revives features whose pre-activation ranks high but falls outside the active set.

\paragraph{Vision adaptation.} Two details follow the vision setting rather than the language setting the CLT was developed in. First, only patch tokens are processed by the CLT. The CLS token bypasses the CLT and runs through the original MLP unchanged, and patch normalisation statistics are computed separately from CLS. Second, the encoder reads from the residual immediately before the second LayerNorm of each block (the input to the original MLP) after a per-(model, layer) standardisation by precomputed mean and variance. The decoder writes back into the post-MLP residual after de-standardisation.

\paragraph{Local replacement model.} A trained CLT alone does not give us a circuit. To extract one, we want to know, on a single input, how much each upstream feature contributed to each downstream feature and to the final logit. These contributions are not well-defined a priori, since attention, LayerNorm, and the MLP couple residual-stream coordinates nonlinearly. We sidestep the nonlinearities by replacing them with their values on the image of interest, leaving a linear forward pass on top of which attribution becomes a single inner product.

Concretely, attribution operates on a frozen replacement of model $M$ in which (i) attention patterns and LayerNorm scales are recorded on a clean forward pass and held fixed, (ii) the CLT replaces the MLPs in the CLT span, and (iii) the MLP outputs (now CLT reconstructions) are detached from the gradient graph. The resulting forward pass is linear in the residual stream at the observed activation. Gradients flow through residual additions and through frozen-pattern attention, but not through the MLP nonlinearity. We write $\boldsymbol{r}^{M, \ell}_p \in \mathbb{R}^{d_\text{model}}$ for the residual at layer $\ell$ and patch position $p$ produced by this replacement model.

\paragraph{Edge attribution.} An edge $A^M_{s \to t}$ in the attribution graph measures, for the current image, how much source feature $s$ contributes to the activation of target feature $t$. Because the replacement model is linear, this contribution has a closed form. A target node $t$ is identified by its CLT layer $\ell_t$, patch position $p_t$, and feature index $f_t$, with encoder direction $\boldsymbol{e}^M_t = \boldsymbol{E}^M_{\ell_t}[f_t, :]^\top$. Its activation is the inner product between this direction and the residual at $(\ell_t, p_t)$,
\[
  a^M_t \;=\; (\boldsymbol{e}^M_t)^\top\, \boldsymbol{r}^{M, \ell_t}_{p_t}.
\]
A source node $s$ at $(\ell_s, p_s, f_s)$ with activation $z^M_s$ writes the vector $z^M_s\, \boldsymbol{D}^M_{\ell_s, w}[f_s, :]$ into each layer $w$ from $\ell_s$ up to $\ell_t$. Pushing this write through the linear replacement model to $(\ell_t, p_t)$ and projecting onto $\boldsymbol{e}^M_t$ gives
\begin{equation}
  A^M_{s \to t} \;=\; z^M_s \sum_{\ell_s \le w < \ell_t} \boldsymbol{D}^M_{\ell_s, w}[f_s, :]\, \boldsymbol{J}^{M,\bullet}_{w \to \ell_t}\, \boldsymbol{e}^M_t,
  \label{eq:edge-attribution}
\end{equation}
where $\boldsymbol{D}^M_{\ell_s, w}[f_s, :]$ is the $f_s$-th row of $\boldsymbol{D}^M_{\ell_s, w}$ and $\boldsymbol{J}^{M,\bullet}_{w \to \ell_t}$ is the Jacobian of $\boldsymbol{r}^{M, \ell_t}_{p_t}$ with respect to the residual at $(w, p_s)$ through the replacement model. The bullet indicates that this Jacobian is taken with the CLT outputs detached, so it captures only paths through residual additions and frozen attention. We never form $\boldsymbol{J}^{M,\bullet}$ explicitly. A single backward pass from $a^M_t$ produces the gradient at every write-layer residual, and gradient hooks contract those gradients against the active decoder rows \citep{ameisen2025circuit}. Embedding nodes (the pre-CLT residual at the input boundary of the CLT span) and error nodes (the per-layer reconstruction residual $\boldsymbol{Y}^M_w - \widehat{\boldsymbol{Y}}^M_w$) enter as additional source vectors of the same form, accounting for content the CLT features do not explain. Stacking all source-target attributions gives a weighted directed graph $\boldsymbol{A}^M$ with node ordering $[\,\text{features}\,|\,\text{errors}\,|\,\text{inputs}\,|\,\text{logit}\,]$.

\paragraph{Indirect-influence pruning.} The full graph is too dense to interpret directly. A single image typically activates thousands of features and the goal of pruning is to keep only those that materially affect the prediction. The direct edge weight $A^M_{s \to t}$ measures one-hop contribution, which undercounts a node's importance when its influence on the logit flows through chains of intermediate features. We therefore rank nodes by their \emph{indirect influence}, the sum of contributions over all such chains.

To compute it, take the absolute adjacency $|\boldsymbol{A}^M|$, normalise its rows to sum to one to get $\widetilde{\boldsymbol{A}}^M$, place a one-hot weight $\boldsymbol{w}$ on the logit, and form
\begin{equation}
  (\boldsymbol{\phi}^M)^\top \;=\; \sum_{k \ge 1} \boldsymbol{w}^\top \big(\widetilde{\boldsymbol{A}}^M\big)^k \;=\; \boldsymbol{w}^\top \widetilde{\boldsymbol{A}}^M\big(\mathbf{I} - \widetilde{\boldsymbol{A}}^M\big)^{-1},
  \label{eq:neumann}
\end{equation}
where $\phi^M_v$ is the indirect influence of node $v$ on the logit, and the closed form on the right is the geometric (Neumann) sum of the series on the left. In practice we compute Eq.~\ref{eq:neumann} by power iteration. Operationally, the logit's unit weight is propagated backward to its parents in proportion to normalised edge magnitudes, then redistributed further upstream, until the propagated mass has decayed.

Pruning then proceeds in two passes. Nodes are ranked by $\phi^M_v$ and the smallest set whose cumulative influence reaches a threshold $\tau_n$ (default $0.8$) is kept. Edges are then pruned by an analogous influence-weighted score against $\tau_e$ (default $0.98$). Inputs and the logit are always retained. A final cleanup iteratively drops feature nodes that have no outgoing edge to a kept downstream node, or that have no incoming edge except at the first CLT layer. Such nodes cannot lie on any path from input to logit and so cannot affect the prediction. The resulting subgraph is the per-image circuit for model $M$.

\subsection{From Per-Image to Class-Level Circuits}
\label{sec:appendix:class-circuits}

Circuit extraction in the CLT literature operates on a single input, but the natural functional unit of a vision classifier is the class, so we build circuits at the class level. For class $c$, we extract a per-image circuit $C^M_{c,i}$ on model $M$ for each image $i$ in a build set $\mathcal{I}_c$, using the attribution-graph pipeline of \S\ref{sec:appendix:clt-recap}, and take their union as the class-level circuit,
\[
  C^M_c \;=\; \bigcup_{i \in \mathcal{I}_c} C^M_{c, i}.
\]
 A feature or edge is kept if it appears in the circuit of at least one build image. To test stricter merges, we also keep only the elements that appear in at least a fraction $\tau$ of the build images. A threshold of $\tau = 0$ gives the union, and $\tau = 1$ keeps only elements present in every build image.

\begin{figure}[t]
  \centering
  \includegraphics[width=\linewidth]{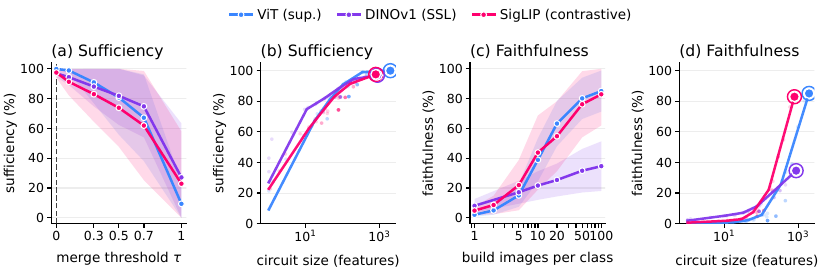}
  \caption{\textbf{Class-level circuit construction on STL10.} Sufficiency (a, b) and faithfulness (c, d) of the class-level circuit for one model of each pair, as the merge threshold $\tau$ varies from the union ($\tau = 0$) to the intersection across build images ($\tau = 1$) with $100$ build images (a), as the number of build images grows under the union (c), and against the resulting circuit size (b, d). Open circles mark the configuration we use ($100$ build images, $\tau = 0$).}
  \label{fig:circuit-construction}
\end{figure}

We evaluate a circuit with two masked forward passes. Sufficiency is the classification accuracy when only the circuit's features are active, and faithfulness is one minus the accuracy when the circuit's features are ablated, so it is high when the model depends on the circuit. Fig.~\ref{fig:circuit-construction} varies the merge threshold and the number of build images on STL10. With $100$ build images, the union recovers $97$--$100\%$ sufficiency, and raising $\tau$ shrinks the circuit and lowers sufficiency to $9$--$27\%$ at $\tau = 1$ (panels a, b). Faithfulness grows with the number of build images and is still rising slightly at $100$, reaching $85\%$ for ViT and $83\%$ for SigLIP, while DinoV1's union circuit reaches $35\%$ (panel c). We use the union over $100$ build images, the largest build set we evaluated, throughout. The cross-model metrics in \S\ref{sec:experiments} are computed on these class-level circuits, with features matched across models through the universal slice (\S\ref{sec:method:uclt}).

\subsection{Training Details and Hyperparameters}
\label{sec:appendix:training}

This subsection collects the hyperparameters, schedules, and implementation choices used to train the \algname{}s reported in the main paper. The values are summarised in Table~\ref{tab:appendix:hparams}.
\paragraph{Architecture sizing.} The CLT replaces the MLPs of blocks $[L_s, L_e) = [6, 12)$ in each model, the last six of the 12 blocks of the
ViT-Base backbone. Per-model encoders and decoders operate at $d_\text{model} = 768$. The feature space has $d_\text{univ} = 3072$ universal dimensions ($4 d_\text{model}$) and $d_\text{spec} = 1536$ specific dimensions per model ($2 d_\text{model}$), for $d_\text{feat} = 4608$ total.
Encoders are MLPs with batch normalisation, and decoders are linear layers with $L_2$-normalised rows.
\begin{table}[h]\centering
\caption{\textbf{Universal Circuit training hyperparameters.} All pairs on a dataset use the same settings.}\label{tab:appendix:hparams}
\begin{tabular}{lrr}\toprule
\textbf{Hyperparameter} & \textbf{STL10} & \textbf{ImageNet-100} \\\midrule
CLT span $[L_s, L_e)$ & \multicolumn{2}{c}{$[6, 12)$} \\$d_\text{model}$ & \multicolumn{2}{c}{$768$} \\
$d_\text{univ}$, $d_\text{spec}$ & \multicolumn{2}{c}{$3072$, $1536$} \\Top-$k$ universal (initial $\to$ final) & \multicolumn{2}{c}{$256 \to 32$} \\
Top-$k$ specific (initial $\to$ final) & \multicolumn{2}{c}{$64 \to 16$} \\$\lambda_\text{cross}$ & \multicolumn{2}{c}{$1.0$} \\
$\lambda_\text{e2e}$ (target) & \multicolumn{2}{c}{$3.0$} \\
$\lambda_\text{aux}$ & \multicolumn{2}{c}{$0.1$} \\
\midrule
Optimizer & \multicolumn{2}{c}{AdamW} \\
Learning rate (peak) & $3 \times 10^{-2}$ & $3 \times 10^{-3}$ \\
Final learning rate & \multicolumn{2}{c}{$10^{-6}$} \\
Weight decay & \multicolumn{2}{c}{$10^{-5}$} \\
Gradient clipping (max norm) & \multicolumn{2}{c}{$1.0$} \\
Batch size (effective) & $32$ ($128$) & $64$ ($256$) \\
Epochs & $150$ & $40$ \\
LR warmup (epochs) & $5$ & $1.4$ \\
Top-$k$ warmup, anneal (epochs) & $20$, $40$ & $5.4$, $10.6$ \\
$\lambda_\text{e2e}$ ramp start, duration (epochs) & $40$, $20$ & $10.6$, $5.4$ \\
Specific-dropout $p$ (start $\to$ final) & \multicolumn{2}{c}{$1.0 \to 0.5$} \\
Specific-dropout hold, ramp (epochs) & $40$, $20$ & $10.6$, $10.6$ \\
\bottomrule
\end{tabular}
\end{table}

\paragraph{Models and classification head.} Given two frozen pretrained vision transformers $M_A, M_B$ that may differ in training objective and data, we put both models on a common evaluation footing by discarding each backbone's native head and attaching a randomly initialized linear classifier over mean-pooled patch tokens, trained from scratch on the target dataset with the backbone frozen. Mean-pooling weights every patch equally, ensuring the CLT features trained against this objective must be spatially consistent to contribute to the logit. Attention-pool readouts such as SigLIP's, by contrast, are optimised for image--text alignment and known to discard spatial detail \citep{zhou2022maskclip, beyer2024paligemma}. Holding the head architecture constant across pairs leaves only the upstream training objective and data as the variables we sweep, and gives each model a softmax over the same target classes against which the CLT's end-to-end objective is defined.

\paragraph{Compute.}
\label{sec:appendix:compute}
We train each STL10 \algname{} for $150$ epochs on two NVIDIA L40 GPUs, with the frozen model pair on one device and the \algname{} on the other, in about $9$ hours. Each ImageNet-100 \algname{} trains for $40$ epochs on a single L40 in about $75$ hours. ImageNet-100 has about $25\times$ more training images than STL10, so these $40$ epochs cover roughly seven times as many samples as the $150$ STL10 epochs. Circuit extraction runs on one GPU with a peak memory of about $6$\,GB, and building the class-level circuits for one pair takes about $2$ hours on STL10 and about $16$ hours on ImageNet-100. The results reported in the paper used roughly $330$ GPU-hours. The full project, including exploratory runs and ablations not reported here, used roughly $3{,}000$ GPU-hours.

\paragraph{Curricula.} Three quantities are annealed during training. Top-$k$ on each slice follows a piecewise-linear schedule. It holds at the initial value during a warmup window, decreases linearly to the final value over the anneal window, and stays there for the rest of training. Starting dense and ending sparse helps the encoder bank populate features before the budget tightens. The end-to-end weight $\lambda_\text{e2e}$ is held at $0$ during a reconstruction-only window then ramped linearly to its target. Specific dropout zeroes the target's specific slice $\boldsymbol{S}^B_s$ in the cross-prediction hybrid with probability $p$, independently at each layer, before the hybrid code is decoded through the target's bank. We hold $p = 1.0$ for an initial window, ramp linearly to $p = 0.5$, and hold at $0.5$ for the rest of training.

\paragraph{Auxiliary loss.} The auxiliary term $\mathcal{L}^M_\text{aux}$ is the top-$k$ auxiliary loss \citep{gao2024scaling} computed against the residual reconstruction error. Features whose pre-activations rank in the top-$k_\text{aux}$ but did not make the top-$k$ active set are decoded against the residual $\boldsymbol{Y}^M_w - \widehat{\boldsymbol{Y}}^M_w$, providing a gradient signal that revives features which would otherwise stay dead. Cross-prediction uses the same auxiliary form computed through the target model's decoder bank, so dead-feature recovery in cross-prediction is local to each model's own bank.

\paragraph{Per-model preprocessing.} Each model uses its own preprocessing transform. All three models take $224 \times 224$ inputs, so STL10's $96 \times 96$ images are upsampled bicubically to $224$.

\subsection{Ablations of the Training Objective}
\label{sec:appendix:ablations}

To test whether the alignment UC finds is produced by its training objective
or by the models themselves, we train three capacity-matched variants on
DinoV1--ViT and SigLIP--ViT for both datasets. The no-joint-TopK variant
removes the shared mask, the no-cross-prediction variant removes the
cross-prediction loss, and the independent variant trains a separate CLT per
model. The no-joint-TopK and independent variants therefore have a single
feature pool, with no universal or model-specific partition.

Cross-prediction is the component that produces the alignment
(Table~\ref{tab:appendix:ablations}). We measure alignment by whether each
universal feature responds to the same images in both models before the joint
mask is applied (pre-mask correlation), and by the fraction of the partner's
class-circuit features that ViT's circuit also keeps (shared fraction).
Removing cross-prediction drops the pre-mask correlation to near zero and the
shared fraction from $47$--$68\%$ to $11$--$16\%$ on both pairs and both
datasets, even though this variant keeps the joint mask. Independent CLTs,
trained with neither component, show no alignment on either measure.

Joint TopK improves how well each model's features reconstruct the other's
computation. Cross-prediction $R^2$, the mean of predicting each model's MLP
output from the other model's features, is $1.6$ to $2$ times higher with
joint TopK than without it. Joint TopK also provides the universal and
model-specific partition that \S\ref{sec:exp:sufficiency} and
\S\ref{sec:method:bridge} rely on.

\begin{table}[H]
  \centering
  \caption{\textbf{Ablations of the UC training objective.} All variants are
  capacity-matched. Feature correlation is the pre-mask correlation averaged
  over each class's intersection features. Edge agreement is the edge Jaccard
  on the features both circuits keep, relative to each variant's own rewired
  baseline, and is not comparable across variants. Circuits are built on the
  training split and evaluated on the full test split.}
  \label{tab:appendix:ablations}
  \small
  \setlength{\tabcolsep}{3.2pt}
  \begin{tabular}{@{}l cc cc cc cc cc@{}}
    \toprule
    & \multicolumn{2}{c}{Cross-pred.\ $R^2$}
    & \multicolumn{2}{c}{Pre-mask corr.}
    & \multicolumn{2}{c}{Shared frac.}
    & \multicolumn{2}{c}{Feature corr.}
    & \multicolumn{2}{c}{Edge agr.} \\
    \cmidrule(lr){2-3}\cmidrule(lr){4-5}\cmidrule(lr){6-7}\cmidrule(lr){8-9}\cmidrule(l){10-11}
    Variant & D--V & S--V & D--V & S--V & D--V & S--V & D--V & S--V & D--V & S--V \\
    \midrule
    \multicolumn{11}{@{}l}{\textit{STL10 (10 classes)}} \\
    Full UC (ours)        & $0.69$  & $0.63$  & $0.49$ & $0.49$ & 68\% & 63\% & $0.91$ & $0.81$ & 3.7$\times$ & 3.2$\times$ \\
    No joint TopK         & $0.43$  & $0.34$  & $0.44$ & $0.45$ & 62\% & 54\% & $0.89$ & $0.83$ & 3.5$\times$ & 2.6$\times$ \\
    No cross-prediction   & $0.02$  & $0.11$  & $0.05$ & $0.08$ & 15\% & 14\% & $0.27$ & $0.39$ & 2.4$\times$ & 1.9$\times$ \\
    Independent CLTs      & $-0.81$ & $-0.73$ & $0.00$ & $0.00$ &  8\% &  7\% & $0.04$ & $0.05$ & 1.0$\times$ & 1.0$\times$ \\
    \midrule
    \multicolumn{11}{@{}l}{\textit{ImageNet-100 (100 classes)}} \\
    Full UC (ours)        & $0.64$  & $0.57$  & $0.57$ & $0.52$ & 58\% & 47\% & $0.92$ & $0.77$ & 2.9$\times$ & 2.3$\times$ \\
    No joint TopK         & $0.36$  & $0.29$  & $0.35$ & $0.45$ & 53\% & 26\% & $0.91$ & $0.84$ & 3.1$\times$ & 2.7$\times$ \\
    No cross-prediction   & $0.06$  & $0.16$  & $0.07$ & $0.09$ & 16\% & 11\% & $0.29$ & $0.41$ & 2.4$\times$ & 1.6$\times$ \\
    Independent CLTs      & $-0.73$ & $-0.59$ & $0.00$ & $0.00$ &  7\% &  7\% & $0.03$ & $0.03$ & 1.0$\times$ & 1.2$\times$ \\
    \bottomrule
  \end{tabular}
  \par\smallskip
  {\footnotesize D--V is DinoV1--ViT and S--V is SigLIP--ViT. No ablations were trained for ViT--ViT.}
\end{table}

Most of the cross-model alignment is present before the joint mask is applied
(Table~\ref{tab:appendix:premask-retention}). For full UC, we compare how
strongly each universal feature's activation correlates across the two models
before the mask, as in \S\ref{sec:exp:alignment}, with the same correlation after it.
Before the mask, the correlation is already $61$--$78\%$ of its post-mask value
on ImageNet-100 and $69$--$91\%$ on STL10, highest for ViT--ViT and lowest for
SigLIP--ViT on both datasets. The model-specific slice, which never passes
through the joint mask, stays near zero under both measurements.

\begin{table}[H]
  \centering
  \caption{\textbf{Cross-model correlation of universal features before and
  after the joint mask, for full UC.} Correlation across test images of each
  feature's activation in the two models, averaged over features. Retention is
  the pre-mask value divided by the post-mask value.}
  \label{tab:appendix:premask-retention}
  \small
  \begin{tabular}{@{}l ccc ccc@{}}
    \toprule
    & \multicolumn{3}{c}{STL10} & \multicolumn{3}{c}{ImageNet-100} \\
    \cmidrule(lr){2-4}\cmidrule(l){5-7}
    Pair & Post-mask & Pre-mask & Retention & Post-mask & Pre-mask & Retention \\
    \midrule
    ViT--ViT    & $0.77$ & $0.70$ & 91\% & $0.92$ & $0.72$ & 78\% \\
    DinoV1--ViT & $0.63$ & $0.49$ & 78\% & $0.81$ & $0.57$ & 71\% \\
    SigLIP--ViT & $0.72$ & $0.49$ & 69\% & $0.87$ & $0.52$ & 61\% \\
    \bottomrule
  \end{tabular}
\end{table}

\subsection{Joint Activation Maximization}
\label{sec:appendix:MACO}

We visualize Universal Circuit features with activation maximization, adapting the Coordinated Activation Maximization (CAM) objective of
\citet{thasarathan2025universal}. CAM was defined for a universal sparse autoencoder trained on the final-layer activations of each model. For a
shared concept index, it optimizes a separate input $\boldsymbol{x}^{M, \star}$ \emph{per} model to maximize that model's encoder activation for
the concept, regularized by the MACO Fourier-phase prior $\mathcal{R}$ of \citet{fel2023unlocking}. We modify CAM in two ways for our cross-layer
setting. First, since our goal is to see whether decoder directions align across models, the main term rewards alignment of the MLP output with
the feature's decoder direction, and CAM's encoder activation is kept as a regularizer. Second, we optimize a \emph{single} image shared by both models rather than one input per model, so that the same image activates the universal feature in both CLTs.

\paragraph{Per-model dual score.} Fix a CLT layer $\ell$ and a universal feature index $f$. For an image $\boldsymbol{x}$ presented to model $M$ (with $M$'s native input preprocessing and the per-(model, layer) standardization from \S\ref{sec:appendix:clt-recap}), we define two scalar quantities.
\begin{itemize}[topsep=2pt,itemsep=2pt,leftmargin=*]
  \item The \emph{decoder alignment} $c^M_f(\boldsymbol{x})$ is the patch-averaged cosine between $M$'s standardized MLP output and the $L_2$-normalized self-decoder direction $\boldsymbol{d}^M_f = \boldsymbol{D}^M_{\ell, \ell}[f, :]$, with each cosine clamped at zero before averaging.
  \item The \emph{encoder firing} $z^M_f(\boldsymbol{x}) = [\boldsymbol{E}^M_\ell(\boldsymbol{x})]_f$ is CAM's term evaluated at the CLT layer rather than the final layer, mean-pooled over patches.
\end{itemize}
The per-model score is their sum,
\begin{equation}
   \mathcal{S}^M_f(\boldsymbol{x}) \;=\; c^M_f(\boldsymbol{x}) \;+\; \lambda_z\, z^M_f(\boldsymbol{x}),
   \label{eq:maco-dual}
\end{equation}
with $\lambda_z = 1$ throughout. The encoder term $z^M_f$ requires the image to also make the encoder fire the feature. We include it as an empirical regularizer that we found produced more structurally coherent visualizations that also aligned strongly with the decoder direction $\boldsymbol{d}^M_f$ when fed back through $M$. The cosine is clamped because the unbounded objective of \citet{fel2023unlocking, thasarathan2025universal} can otherwise be satisfied by inflating residual magnitudes along $\boldsymbol{d}^M_f$ rather than aligning patch directions.

\paragraph{Joint objective across models.} Joint TopK and hybrid cross-prediction train each universal index $(\ell, f)$ to represent the same concept in both models (\S\ref{sec:method:uclt}). We exploit this by optimizing a \emph{single} shared image $\boldsymbol{x}^\star$ that maximizes the average per-model score,
\begin{equation}
  \boldsymbol{x}^\star \;=\; \arg\max_{\boldsymbol{x}}\ \frac{1}{2}\sum_{M \in \{A, B\}} \mathcal{S}^{M}_f(\boldsymbol{x}) \;-\; \lambda\, \mathcal{R}(\boldsymbol{x}),
  \label{eq:maco-joint}
\end{equation}
where $\mathcal{R}$ is the MACO regularizer of \citet{fel2023unlocking}. Whereas CAM produces one optimized input per model, Eq.~\ref{eq:maco-joint} returns a single image that visualizes how the same universal feature manifests in both models on identical pixels.

\subsection{Absolute Accuracies of Intersection Circuits}
\label{sec:appendix:absolute-accuracies}

The intersection recovers most of each model's full-circuit accuracy in every
pair on both datasets (Table~\ref{tab:appendix:absolute}). Measured as
per-class sufficiency (\S\ref{sec:exp:sufficiency}), it keeps $78$--$100\%$ of
the full circuit's accuracy, with SigLIP on ImageNet-100 as the one exception
at $31\%$. The circuits are extracted from a faithful replacement, since
substituting the CLT for the MLPs lowers the whole model's top-1 test accuracy
by at most $0.8$ points. The last column points to why SigLIP is the
exception. It gives the share of each class circuit drawn from the
model-specific slice, which grows as the pair diverges and reaches three
quarters of SigLIP's circuit on ImageNet-100.

Adding SigLIP's own specific features back to the intersection recovers nearly
all of its missing accuracy (Table~\ref{tab:appendix:expansion}). On
ImageNet-100 they raise SigLIP from $27\%$ to $81\%$, close to its full circuit
at $86\%$. The same number of randomly chosen specific features, matched per
layer and averaged over three seeds, leaves every model unchanged, and
SigLIP's remaining universal features, those its circuit keeps outside the
intersection, recover only a small part of the gap. The missing accuracy
therefore lies in the particular specific features SigLIP's circuit selects.
DinoV1 follows the same pattern with a smaller gap.

\begin{table}[H]
  \centering
  \caption{\textbf{Absolute accuracies (\%) of the base model, the CLT
  replacement, the full class circuit and the intersection circuit, and the
  composition of each class circuit.} Intersection / full is the intersection circuit's accuracy relative to the full circuit's. Specific share is the fraction of the class circuit's features drawn from the model-specific slice. Circuits are built on the training split and evaluated on the full test split, with frozen classification heads.}
  \label{tab:appendix:absolute}
  \small
  \begin{tabular}{@{}ll ccccc c@{}}
    \toprule
    Pair & Model & Base & \begin{tabular}[b]{@{}c@{}}CLT\\replacement\end{tabular} & \begin{tabular}[b]{@{}c@{}}Full\\circuit\end{tabular} & Intersection & \begin{tabular}[b]{@{}c@{}}Intersection\\/ full\end{tabular} & \begin{tabular}[b]{@{}c@{}}Specific\\share\end{tabular} \\
    \midrule
    \multicolumn{8}{@{}l}{\textit{STL10 (10 classes)}} \\
    \multirow{2}{*}{ViT--ViT}    & ViT     & 99.5 & 99.5 & 99.9  & 99.6 & 100\% & 24\% \\
                                 & ViT$'$  & 99.6 & 99.5 & 100.0 & 99.3 &  99\% & 24\% \\
    \cmidrule(l){2-8}
    \multirow{2}{*}{DinoV1--ViT} & ViT     & 99.5 & 99.4 & 99.9  & 96.2 &  96\% & 50\% \\
                                 & DinoV1  & 96.4 & 96.9 & 96.7  & 91.4 &  95\% & 57\% \\
    \cmidrule(l){2-8}
    \multirow{2}{*}{SigLIP--ViT} & ViT     & 99.5 & 99.5 & 100.0 & 88.5 &  88\% & 51\% \\
                                 & SigLIP  & 98.8 & 98.4 & 97.4  & 81.0 &  83\% & 60\% \\
    \midrule
    \multicolumn{8}{@{}l}{\textit{ImageNet-100 (100 classes)}} \\
    \multirow{2}{*}{ViT--ViT}    & ViT     & 95.1 & 94.6 & 97.6  & 96.3 &  99\% & 37\% \\
                                 & ViT$'$  & 94.0 & 93.4 & 97.5  & 92.6 &  95\% & 39\% \\
    \cmidrule(l){2-8}
    \multirow{2}{*}{DinoV1--ViT} & ViT     & 95.1 & 94.6 & 97.3  & 88.6 &  91\% & 52\% \\
                                 & DinoV1  & 87.1 & 86.8 & 87.7  & 77.2 &  88\% & 63\% \\
    \cmidrule(l){2-8}
    \multirow{2}{*}{SigLIP--ViT} & ViT     & 95.1 & 94.3 & 97.2  & 76.0 &  78\% & 57\% \\
                                 & SigLIP  & 93.9 & 93.4 & 85.9  & 26.6 &  31\% & 75\% \\
    \bottomrule
  \end{tabular}
\end{table}

\begin{table}[H]
  \centering
  \caption{\textbf{Accuracy (\%) of the intersection circuit with features
  from the full circuit added back.} Random specific features are
  count-matched per layer to the model's own specific features and averaged
  over three seeds. Same protocol as Table~\ref{tab:appendix:absolute}.}
  \label{tab:appendix:expansion}
  \small
  \begin{tabular}{@{}ll c ccc c@{}}
    \toprule
    & & & \multicolumn{3}{c}{Intersection plus} & \\
    \cmidrule(lr){4-6}
    Pair & Model & Intersection & \begin{tabular}[b]{@{}c@{}}own\\specific\end{tabular} & \begin{tabular}[b]{@{}c@{}}random\\specific\end{tabular} & \begin{tabular}[b]{@{}c@{}}own remaining\\universal\end{tabular} & \begin{tabular}[b]{@{}c@{}}Full\\circuit\end{tabular} \\
    \midrule
    \multicolumn{7}{@{}l}{\textit{STL10 (10 classes)}} \\
    \multirow{2}{*}{DinoV1--ViT} & ViT    & 96.2 & 99.7 & 96.3 & 99.2 & 99.9  \\
                                 & DinoV1 & 91.4 & 96.3 & 91.4 & 92.7 & 96.7  \\
    \cmidrule(l){2-7}
    \multirow{2}{*}{SigLIP--ViT} & ViT    & 88.5 & 99.0 & 88.5 & 99.4 & 100.0 \\
                                 & SigLIP & 81.0 & 96.8 & 81.0 & 86.4 & 97.4  \\
    \midrule
    \multicolumn{7}{@{}l}{\textit{ImageNet-100 (100 classes)}} \\
    \multirow{2}{*}{DinoV1--ViT} & ViT    & 88.6 & 96.5 & 88.7 & 94.9 & 97.3  \\
                                 & DinoV1 & 77.2 & 87.0 & 77.3 & 79.6 & 87.7  \\
    \cmidrule(l){2-7}
    \multirow{2}{*}{SigLIP--ViT} & ViT    & 76.0 & 95.0 & 76.3 & 94.7 & 97.2  \\
                                 & SigLIP & 26.6 & 80.8 & 27.1 & 35.7 & 85.9  \\
    \bottomrule
  \end{tabular}
\end{table}

\subsection{Pool-Membership Sufficiency}
\label{sec:appendix:pool-membership}

\begin{figure}[h]
    \centering
    \includegraphics[width=\linewidth]{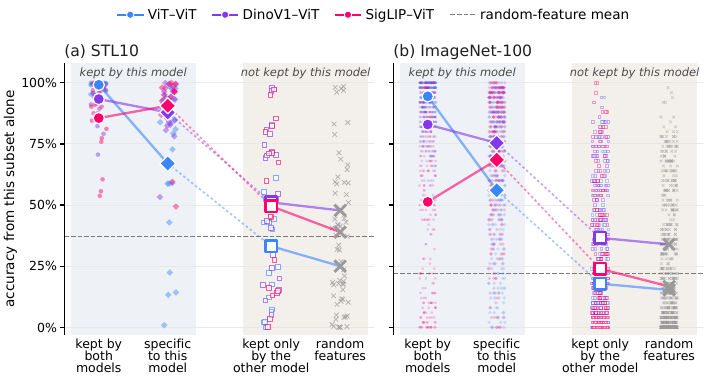}
    \caption{\textbf{Accuracy from each feature subset alone.} For (a) STL10 and (b) ImageNet-100, each model's class circuit is restricted to one of four feature subsets, namely the universal features both models keep, its own model-specific features, the universal features only the other model keeps, or the same number of random universal features. Large markers show the mean for each pair, small markers individual classes and both models, and the dashed line the mean accuracy of random features.}
    \label{fig:pool-membership}
\end{figure}

Universal features that only the partner's circuit keeps classify close to random in every model except SigLIP. We restrict each model to one subset of features and measure per-class accuracy as in \S\ref{sec:exp:sufficiency}. The subsets are the intersection, the model's own specific features, the universal features kept only by the partner's circuit, and the same number of randomly chosen universal features that neither circuit keeps, matched layer by layer (Fig.~\ref{fig:pool-membership}). Because the subsets differ in size, Table~\ref{tab:appendix:pool-size-matched} compares them at an equal $32$ features. At this size the intersection classifies best in every model, and partner-only features score within two points of the random control everywhere except SigLIP. In SigLIP, the features only ViT keeps classify above random but below the intersection, consistent with SigLIP's circuit drawing most heavily on its model-specific slice (Table~\ref{tab:appendix:absolute}). Model-specific features also become more relevant as the pair diverges, and on SigLIP--ViT they classify better than the intersection in both models.

\begin{table}[H]
  \centering
  \caption{\textbf{Accuracy (\%) with $32$ universal features from each subset.} Partner-only features are kept only by the other model's circuit, and random features are kept by neither circuit and matched layer by layer. Averaged over classes with at least $32$ features in every subset.}
  \label{tab:appendix:pool-size-matched}
  \small
  \begin{tabular}{@{}ll ccc c@{}}
    \toprule
    Pair & Model & Intersection & Partner-only & Random & Classes \\
    \midrule
    \multicolumn{6}{@{}l}{\textit{STL10}} \\
    \multirow{2}{*}{ViT--ViT}    & ViT      & 80.4 & 31.8 & 32.3 & 10/10 \\
                                 & ViT$'$   & 57.8 & 18.8 & 18.2 & 10/10 \\
    \cmidrule(l){2-6}
    \multirow{2}{*}{DinoV1--ViT} & ViT      & 76.0 & 33.9 & 33.1 & 10/10 \\
                                 & DinoV1   & 79.3 & 61.4 & 59.8 & 10/10 \\
    \cmidrule(l){2-6}
    \multirow{2}{*}{SigLIP--ViT} & ViT      & 70.5 & 35.1 & 32.7 & 10/10 \\
                                 & SigLIP   & 59.6 & 42.5 & 36.9 & 10/10 \\
    \midrule
    \multicolumn{6}{@{}l}{\textit{ImageNet-100}} \\
    \multirow{2}{*}{ViT--ViT}    & ViT      & 83.2 & 24.9 & 24.0 & 100/100 \\
                                 & ViT$'$   & 61.7 & 6.0 & 5.6 & 100/100 \\
    \cmidrule(l){2-6}
    \multirow{2}{*}{DinoV1--ViT} & ViT      & 79.1 & 25.7 & 24.3 & 100/100 \\
                                 & DinoV1   & 69.4 & 42.3 & 42.2 & 100/100 \\
    \cmidrule(l){2-6}
    \multirow{2}{*}{SigLIP--ViT} & ViT      & 67.5 & 23.1 & 24.5 & 100/100 \\
                                 & SigLIP   & 14.0 & 10.7 & 7.1 & 100/100 \\
    \bottomrule
  \end{tabular}
\end{table}

\subsection{Edge and Path Agreement}
\label{sec:appendix:edge-path}

The edge agreement in Table~\ref{tab:edge-path-agreement} reflects shared
wiring among the features both circuits keep. Both circuits are restricted to
those features, and each comparison is made against a rewired control that
redraws one model's edges among the same features, holding the number of edges
between each pair of layers fixed. Observed overlap also exceeds a stricter
control that fixes how many edges enter and leave each feature, so the
agreement extends beyond a few highly connected features. Path overlap
compares complete routes from a shared feature with no incoming edge to the
logit, traced in matched per-image circuits. These comparisons are structural,
and the functional tests of \S\ref{sec:exp:sufficiency} act on features
because an edge cannot be masked on its own.

Edge overlap is partial mostly because the two circuits differ in size. On
DinoV1--ViT and SigLIP--ViT, the partner's circuit on the shared features is
two to three times smaller than ViT's
(Table~\ref{tab:appendix:edge-containment}), which caps the possible overlap
at $38$--$51\%$. DinoV1 and SigLIP find most of their paths in ViT's circuits, and the edges they share
with ViT carry about $80\%$ of their attribution, against about half on the
ViT side, where the larger circuit adds edges of its own.

\begin{table}[H]
  \centering
  \caption{\textbf{Size and containment of each model's class circuit on the
  shared features.} Highest possible edge overlap assumes the smaller circuit
  is contained entirely in the larger. Attribution on shared edges is the share
  of a model's edge attribution carried by edges both circuits contain.}
  \label{tab:appendix:edge-containment}
  \small
  \begin{tabular}{@{}ll cccc@{}}
    \toprule
    Pair & Model & Edges
      & \begin{tabular}[b]{@{}c@{}}Paths found\\in partner\end{tabular}
      & \begin{tabular}[b]{@{}c@{}}Attribution on\\shared edges\end{tabular}
      & \begin{tabular}[b]{@{}c@{}}Highest possible\\edge overlap\end{tabular} \\
    \midrule
    \multicolumn{6}{@{}l}{\textit{STL10 (10 classes)}} \\
    \multirow{2}{*}{ViT--ViT}    & ViT     & 41.9k & $0.66$ & 71\% & \multirow{2}{*}{92\%} \\
                                 & ViT$'$  & 40.7k & $0.54$ & 72\% & \\
    \cmidrule(l){2-6}
    \multirow{2}{*}{DinoV1--ViT} & ViT     & 7.6k  & $0.35$ & 54\% & \multirow{2}{*}{38\%} \\
                                 & DinoV1  & 3.1k  & $0.83$ & 81\% & \\
    \cmidrule(l){2-6}
    \multirow{2}{*}{SigLIP--ViT} & ViT     & 2.8k  & $0.58$ & 54\% & \multirow{2}{*}{51\%} \\
                                 & SigLIP  & 1.5k  & $0.80$ & 78\% & \\
    \midrule
    \multicolumn{6}{@{}l}{\textit{ImageNet-100 (100 classes)}} \\
    \multirow{2}{*}{ViT--ViT}    & ViT     & 18.6k & $0.69$ & 78\% & \multirow{2}{*}{92\%} \\
                                 & ViT$'$  & 18.0k & $0.72$ & 78\% & \\
    \cmidrule(l){2-6}
    \multirow{2}{*}{DinoV1--ViT} & ViT     & 4.0k  & $0.44$ & 55\% & \multirow{2}{*}{39\%} \\
                                 & DinoV1  & 1.4k  & $0.89$ & 82\% & \\
    \cmidrule(l){2-6}
    \multirow{2}{*}{SigLIP--ViT} & ViT     & 2.3k  & $0.61$ & 50\% & \multirow{2}{*}{42\%} \\
                                 & SigLIP  & 1.1k  & $0.90$ & 80\% & \\
    \bottomrule
  \end{tabular}
\end{table}

\begin{figure}[H]
  \centering
  \includegraphics[width=\textwidth]{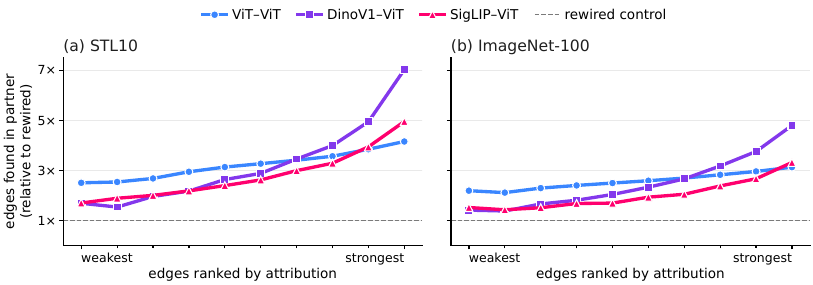}
  \caption{\textbf{Shared edges by attribution strength.} For (a) STL10 and
  (b) ImageNet-100, the larger circuit's edges on the shared features are
  ranked by attribution and split into ten equal groups. Each point is the
  fraction of a group's edges that the smaller circuit also contains, divided
  by the same fraction under the rewired control (dashed line). Averaged over
  classes.}
  \label{fig:appendix:edge-attribution}
\end{figure}

The edges both models keep are also the ones that carry the most attribution
(Fig.~\ref{fig:appendix:edge-attribution}). When the larger circuit's edges
are ranked by attribution, the share found in the smaller circuit rises on
every pair, from at most $2.5$ times the rewired rate among the weakest
edges to $3$--$7$ times among the strongest.

\subsection{Cross-model circuit agreement by layer}
\label{sec:appendix:per-layer}

\begin{figure}[h]
    \centering
    \includegraphics[width=\linewidth]{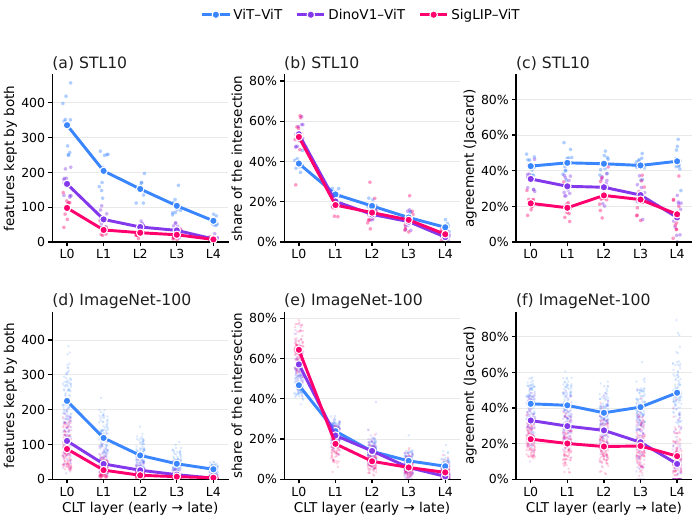}
    \caption{\textbf{Where the cross-model intersection lives, by CLT layer.} For STL10 (top) and ImageNet-100 (bottom), the number of universal features both models' class circuits keep at each layer (a, d), that number as a share of the class's whole intersection (b, e), and the per-layer Jaccard similarity of the two circuits' features (c, f). Lines show the mean over classes and dots individual classes. The final layer is omitted because its intersection is near zero for every pair (\S\ref{sec:appendix:layer-importance}).}
    \label{fig:layer_breakdown}
\end{figure}

The first CLT layer holds the largest share of the intersection, and agreement between the two circuits declines with depth for the more divergent pairs (Fig.~\ref{fig:layer_breakdown}). In every pair and on both datasets, the number of universal features both class circuits keep falls with depth, and ViT--ViT keeps the most at every layer (panels a, d). Dividing each class's per-layer counts by its total intersection shows that DinoV1--ViT and SigLIP--ViT place a larger share of their intersection in the first layer than ViT--ViT does (panels b, e). The per-layer Jaccard, the intersection divided by the union of the two circuits' features at each layer, controls for circuit size (panels c, f). For ViT--ViT it stays roughly constant with depth, between $37\%$ and $48\%$, so its larger early-layer intersection comes from larger early-layer circuits. For DinoV1--ViT it declines steadily with depth. SigLIP--ViT has the lowest agreement of the three pairs in the early layers, and it declines less steadily.

\subsection{Downstream Layer Importance}
\label{sec:appendix:layer-importance}

\begin{figure}[h]
    \centering
    \includegraphics[width=\linewidth]{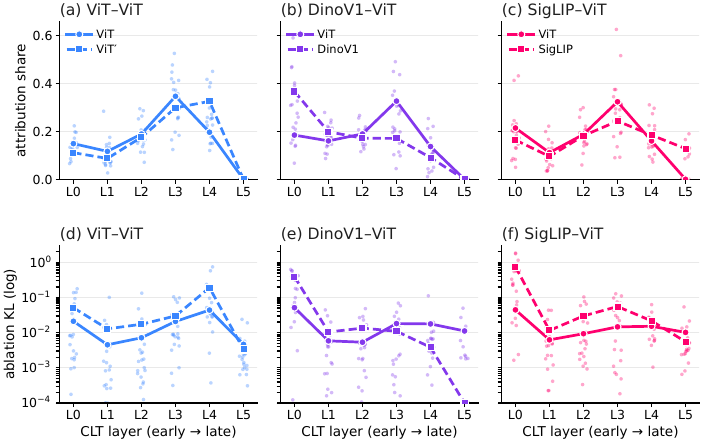}
    \caption{\textbf{Per-layer feature importance on STL10.} For each pair, the share of feature-to-logit attribution at each CLT layer (a--c) and the KL divergence of the output when that layer's features are zeroed, on a log scale (d--f). Solid lines show ViT and dashed lines the partner model, averaged over classes, with dots for individual classes. Measured on four test images per class.}
    \label{fig:supp-layer-importance-stl10}
\end{figure}

\begin{figure}[h]
    \centering
    \includegraphics[width=\linewidth]{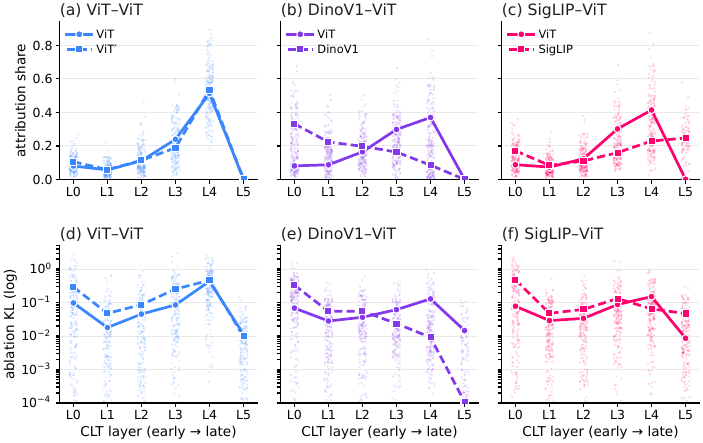}
    \caption{\textbf{Per-layer feature importance on ImageNet-100.}  For each pair, the share of feature-to-logit attribution at each CLT layer (a--c) and the KL divergence of the output when that layer's features are zeroed, on a log scale (d--f). Solid lines show ViT and dashed lines the partner model, averaged over classes, with dots for individual classes. Measured on four test images per class.}
    \label{fig:supp-layer-importance-in100}
\end{figure}

The intersection is nearly empty at the final CLT layer because ViT and DinoV1 make almost no use of that layer, while SigLIP relies on it through its model-specific features (Figs.~\ref{fig:supp-layer-importance-stl10} and~\ref{fig:supp-layer-importance-in100}). We measure each layer by its share of feature-to-logit attribution, the quantity circuit pruning ranks features by, and by the KL divergence of the output when the layer's CLT features are ablated. For ViT and DinoV1, the final layer accounts for at most $0.1\%$ of the attribution, and ablating it changes the output by at most $0.015$ nats on both datasets. Their class circuits accordingly keep fewer than one final-layer feature per class. This is consistent with their training, in which the classifier reads only the CLS token and the final layer's patch-token outputs receive no training signal. Although our mean-pooled head reads these outputs, they carry little class information. SigLIP was instead trained with an attention-pooling head over patch tokens, and its final layer accounts for $13\%$ of its attribution on STL10 and $25\%$ on ImageNet-100. Its class circuits keep $33$ final-layer features per class on STL10 and $86$ on ImageNet-100, $95\%$ and $100\%$ of them model-specific, in line with SigLIP's greater reliance on its own features at finer granularity (\S\ref{sec:exp:sufficiency}).

\subsection{Societal Impacts}
\label{sec:appendix:broader-impact}
\algname{} is a diagnostic interpretability tool. It analyses already-released vision encoders to expose the multi-layer circuits they share, without introducing new generative, classification, or surveillance capabilities. The intended positive impact is to support transparency, auditing, and debugging of vision models, enabling practitioners to identify whether two systems rely on the same internal computation, to localise where their behaviour diverges, and to transfer concept-level probes across models for tasks such as bias diagnosis or failure-mode analysis. We do not foresee a direct path to harmful applications, since the framework operates on frozen, publicly released encoders, releases no scraped data or generative model, and does not improve the capability of the analysed models. A speculative dual-use concern is that improved circuit-level understanding could in principle assist reverse-engineering of proprietary systems. We view this as low-risk in the present setting, which uses publicly released backbones and STL10- and ImageNet-100-scale evaluation, and outweighed by the benefits of open interpretability tooling for safety and accountability.

\end{document}